\documentclass[11pt,a4paper]{article}

\usepackage[T1]{fontenc}
\usepackage{lmodern}
\usepackage{microtype}
\usepackage[margin=1in]{geometry}
\usepackage{array,amsmath,amssymb,amsthm,mathtools}
\usepackage{xcolor}
\usepackage[colorlinks=true,linkcolor=blue!50!black,
  citecolor=blue!50!black,urlcolor=blue!50!black]{hyperref}

\newtheorem{assumption}{Assumption}

\newtheorem{theorem}{Theorem}
\newtheorem{lemma}{Lemma}[section]
\newtheorem{corollary}[lemma]{Corollary}
\newtheorem{remark}[lemma]{Remark}
\newcommand{\R}{\mathbb R}
\newcommand{\E}{\mathbb E}
\newcommand{\Law}{\operatorname{Law}}
\newcommand{\KL}{\operatorname{KL}}
\newcommand{\Ent}{\operatorname{Ent}}
\newcommand{\Var}{\operatorname{Var}}
\newcommand{\op}{\mathrm{op}}
\newcommand{\norm}[1]{\lVert #1\rVert}
\newcommand{\ip}[2]{\langle #1,#2\rangle}
\usepackage{authblk}
\title{KL convergence  of SGLD algorithm under a fourth-moment stochastic-gradient noise assumption}
\author[1,2,3]{Iosif Lytras}
\affil[1]{The University of Edinburgh}
\affil[2]{Archimedes-Athena Research Centre}
\affil[3]{National Technical University of Athens}
\begin{document}
\maketitle

\begin{abstract}
Stochastic gradient Langevin dynamics has been a very popular machine learning algorithm in Machine learning for both sampling and optimization tasks.
The article tackles the problem of bounding the KL divergence of the SGLD algorithm and the Langevin SDE in the long run, under a fourth moment stochastic gradient noise assumption. We also provide non-asymptotic rates of convergence guarantees for the performance of the algorithm from sampling under Log-sobolev inequality matching the state of the art rates of the full-gradient case.
We also provide similar results, for the convex case.
We apply our estimates to give non-asymptotic guarantees for the performance of SGLD algorithm as an optimizer in both non-convex and convex regimes.

\end{abstract}

\section{Introduction}

In Bayesian inference, the posterior density is often easy to evaluate up
to a normalizing constant, yet drawing even one approximate sample can
require many passes through the data. To see where this cost enters,
consider a probability measure on $\R^d$ of the form
\[
 \pi_\beta(dx)=\frac{e^{-\beta u(x)}}{\int_{\R^d}e^{-\beta u(y)}\,dy}\,dx,
 \qquad \beta>0.
\]
The overdamped Langevin diffusion
\[
 dX_t=-\nabla u(X_t)\,dt+\sqrt{2/\beta}\,dB_t
\]
preserves $\pi_\beta$. Its Euler discretization, known as the
unadjusted Langevin algorithm (ULA), takes the form
\[
 X_{k+1}^{\rm ULA}=X_k^{\rm ULA}
 -\lambda\nabla u(X_k^{\rm ULA})+\sqrt{2\lambda/\beta}\,G_{k+1},
\]
where the $G_k$ are independent standard Gaussian vectors.
A basic question is how to choose the step size $\lambda$ and the
number of iterations so that the law of the final iterate is close
to $\pi_\beta$.

Non-asymptotic answers are by now available for log-concave targets
\cite{Dalalyan2017,DurmusMoulines2017,DurmusMoulines2019}, and beyond
log-concavity under functional inequalities, starting with the KL bounds
of Vempala and Wibisono \cite{Vempala2019} under a logarithmic Sobolev
inequality (LSI). We review this literature in
Section~\ref{sec:literature}. The choice of functional inequality matters
here because the initial law may be a point mass. Under LSI we use
short-time smoothing to handle such starts, whereas our faster
Poincar\'e bound uses an initial density in $L^2(\pi_\beta)$.

Each ULA step requires a full gradient evaluation. When $u$ is a sum
over observations, this can require a pass through the entire data set.
Stochastic-gradient Langevin dynamics (SGLD), introduced by Welling and
Teh \cite{WellingTeh2011}, replaces the full gradient by an unbiased
estimate. With step size $\lambda$ the update reads
\[
 Y_{k+1}=Y_k-\lambda H(Y_k,\omega_{k+1})
              +\sqrt{2\lambda/\beta}\,G_{k+1},
 \qquad \E_\omega H(x,\omega)=\nabla u(x).
\]
Here $G_{k+1}$ is standard Gaussian and independent of the fresh oracle
randomness $\omega_{k+1}$. The same recursion is useful in optimization.
As the inverse temperature $\beta$ increases, the Gibbs law places more
weight on low values of $u$. Quantitative sampling guarantees can
therefore be used to bound the expected suboptimality of the final
iterate \cite{Raginsky2017,ZhangAkyildizDamoulasSabanis2023}.

Two time scales enter this argument. The diffusion must run long enough
to approach equilibrium, while the numerical scheme must approximate
the diffusion over the resulting interval. Following the finite-time
perspective of \cite{klframework} and \cite{LytrasNtousis2026}, we first
compare the laws of $Y_N$ and $X_T$ at the same time $T=N\lambda$.
We then study the relative entropy of $Y_N$ with respect to $\pi_\beta$.
Keeping the dependence on $T$ explicit is essential since the time
needed for sampling generally increases with the desired accuracy.

Write $h=\nabla u$. The main difficulty is to quantify the cost of
replacing $h$ by $H$. Put $Z(x,\omega)=H(x,\omega)-h(x)$. If two Euler steps from $x$ use
the same Gaussian increment, their difference is exactly $-\lambda Z$.
This coupling gives a root mean square error of order $\lambda$ even
when $Z$ is centred. The transition laws can be much closer. Indeed,
after translation, one law is Gaussian and the other is its convolution
with the law of $-\lambda Z$. Paulin and Whalley
\cite{PaulinWhalleyConvolution2026,PaulinWhalley2026} exploit this
observation to study invariant measures of stochastic-gradient
samplers. For a simple illustration, if $Z$ is scalar Gaussian with
variance $\sigma^2$, the distance in $W_2$ is precisely
\[
 \sqrt{2\lambda/\beta+\lambda^2\sigma^2}-\sqrt{2\lambda/\beta}
 =\frac{\lambda^2\sigma^2}
 {\sqrt{2\lambda/\beta+\lambda^2\sigma^2}+\sqrt{2\lambda/\beta}}.
\]
Thus an order-$\lambda$ perturbation of a sample changes its law by
only order $\lambda^{3/2}$ in this metric.

Can one retain this gain in relative entropy for the last iterate when
the oracle is discontinuous in the state? Existing KL bounds for SGLD
either give a first-order error in the step size \cite{DasNagarajRaj2023}
or require regular batch drifts, bounded gradient errors and a warm start
\cite{LiWang2025}. Here we
separate the regularity of the mean drift from that of the oracle.
Throughout, $h$ is globally Lipschitz. Apart from measurability,
centring and independence of the fresh randomness, the only condition
we impose on the error is
\[
 \E_\omega\norm{Z(x,\omega)}^4\le C_Z(1+\norm{x}^4).
\]
In particular, the noise distribution may change abruptly with $x$.

\section{Related literature}\label{sec:literature}

We separate the literature according to whether the algorithm uses the full
gradient $h=\nabla u$ or an unbiased estimate $H$. In both cases $\lambda$ is
the step size, and $h$ is Lipschitz unless stated otherwise.

\subsection{Full gradients}

\paragraph{Log-concave targets.}
Non-asymptotic guarantees for ULA were first obtained for smooth log-concave
targets. Dalalyan \cite{Dalalyan2017} and Durmus and Moulines
\cite{DurmusMoulines2017} bounded the error in total variation. For strongly
convex potentials, Durmus and Moulines \cite{DurmusMoulines2019} gave bounds
in $W_2$ and total variation with explicit dependence on the dimension, for
constant and decreasing step sizes. Cheng and Bartlett
\cite{ChengBartlett2018} moved the analysis to relative entropy. They viewed
the diffusion as a gradient flow on the space of probability measures and
obtained KL accuracy $\varepsilon$ in $\widetilde O(d/\varepsilon)$ steps
under strong convexity. Durmus, Majewski and Miasojedow
\cite{DurmusMajewskiMiasojedow2019} developed this optimization viewpoint
further for convex potentials.

\paragraph{Beyond log-concavity.}
Two routes avoid convexity. The first uses couplings. Majka, Mijatovi\'c and
Szpruch \cite{Majka2018} replaced log-concavity by log-concavity at infinity
and derived $W_2$ bounds for Euler schemes with both exact and randomized
drifts. The second uses functional
inequalities. Vempala and Wibisono \cite{Vempala2019} proved KL convergence
of ULA under LSI and a bounded Hessian, without convexity. Erdogdu and
Hosseinzadeh \cite{Erdogdu2021} related the KL rate to the tail growth and
smoothness of the potential, and Erdogdu, Hosseinzadeh and Zhang
\cite{Erdogdu2022} treated the stronger $\chi^2$ and R\'enyi divergences.
Chewi et al.\ \cite{Chewi2022} covered inequalities that interpolate between
Poincar\'e and LSI, and Mousavi-Hosseini et al.\ \cite{Mousavi2023} covered
weak Poincar\'e inequalities, which allow heavy tails.

\paragraph{Order of the discretization error in KL.}
Closest to our approach are the works that sharpen the comparison between the
Euler scheme and the diffusion. Mou et al.\ \cite{MouEtAl2022} improved the
order of the KL error from $\lambda$ to $\lambda^2$ under an additional
smoothness assumption, with polynomial dependence on the time horizon.
Altschuler and Chewi \cite{klframework} developed a local error framework
for KL divergence, which combines strong and weak local errors through
shifted composition and applies to strongly and weakly log-concave
targets and under LSI. We use this framework in Theorems~\ref{thm:main} and
\ref{thm:cvx-main}, where the additional difficulty is the randomness of the
gradient.

\subsection{Stochastic gradients}

\paragraph{Asymptotic theory and the role of the gradient noise.}
The first analyses of SGLD, introduced by Welling and Teh
\cite{WellingTeh2011}, concern its long-run behaviour. For decreasing step
sizes, Teh, Thiery and Vollmer \cite{TehThieryVollmer2016} proved consistency
and a central limit theorem. For a fixed step size, Vollmer, Zygalakis and
Teh \cite{VollmerZygalakisTeh2016} characterized the asymptotic bias and its
dependence on the variance of the stochastic gradient. This dependence
matters in practice. Brosse, Durmus and Moulines
\cite{BrosseDurmusMoulines2018} showed that, when the step size is
inversely proportional to the number of observations, the invariant law of
SGLD can be far from the posterior and close to that of stochastic gradient
descent. One remedy is to reduce the variance of the oracle, by control
variates \cite{BakerFearnheadFoxNemeth2019} or by SAGA and SVRG type
estimators \cite{ChatterjiEtAl2018}. Nemeth and Fearnhead
\cite{NemethFearnhead2021} survey this literature.

\paragraph{Log-concave targets.}
For smooth and strongly log-concave targets, Dalalyan and Karagulyan
\cite{DalalyanKaragulyan2019} obtained non-asymptotic $W_2$ bounds for
Langevin Monte Carlo with inaccurate gradients, and Barkhagen et al.\
\cite{BarkhagenEtAl2021} allowed the gradient estimates to come from a
dependent data stream. More recently, Paulin and
Whalley \cite{PaulinWhalley2026} proved that under strong convexity the
invariant measure of SGLD has a $W_2$ bias of order $\lambda$ when the
gradient error has a fourth moment, and of order $\lambda^{1/2}$ when only a
second moment is available. Their spiked-noise example shows that a second
moment alone cannot give a bound of order $\lambda$ uniformly over noise
laws of fixed variance. This is one motivation for working
with a fourth-moment assumption here.

\paragraph{Non-log-concave targets and optimization.}
Raginsky, Rakhlin and Telgarsky \cite{Raginsky2017} gave finite-time
guarantees for non-convex learning, under dissipativity and smoothness, by
comparing SGLD with the Langevin diffusion. In their analysis the
discretization error accumulates with the time horizon. Xu et al.\
\cite{XuChenZouGu2018} avoided the comparison with the diffusion by working
with the ergodicity of the discrete chain, and Zou, Xu and Gu
\cite{ZouXuGu2021} used a conductance argument to obtain total variation
error $\varepsilon$ within $\widetilde O(d^4\varepsilon^{-2})$ stochastic
gradient evaluations. Chau et al.\ \cite{ChauEtAl2021} derived $W_1$
estimates that are uniform in the number of iterations and allow dependent
data. Zhang et al.\ \cite{ZhangAkyildizDamoulasSabanis2023} replaced the
global conditions on the stochastic gradient by local Lipschitz and local
dissipativity conditions, in which the constants may depend on the data, and
deduced excess-risk bounds from their $W_2$ estimate.

\paragraph{Discontinuous stochastic gradients.}
Sabanis and Zhang \cite{SabanisZhang2020} extended the non-asymptotic
analysis of SGLD to stochastic gradients that are discontinuous in the
state, motivated by the minimization of conditional value at risk. They
replace pathwise regularity by Lipschitz continuity in average and, for a
dissipative non-convex objective, obtain errors of order $\lambda^{1/2}$ in
$W_1$ and $\lambda^{1/4}$ in $W_2$, together with excess-risk bounds. Lim et
al.\ \cite{LimNeufeldSabanisZhang2025} proved the same orders for
e-TH$\varepsilon$O POULA, a tamed algorithm that also allows superlinear
growth. Ding, Sabanis and Zhang \cite{DingSabanisZhang2026} removed the
continuity-in-average condition for a regularized portfolio problem, where
the mean gradient is only one-sided Lipschitz, and kept the order
$\lambda^{1/4}$ in $W_2$ with a polynomial dependence on the number of
assets. We also allow discontinuities in the state, but we require a
Lipschitz mean gradient and measure the error in relative entropy.

\paragraph{Relative entropy.}
Entropy bounds for SGLD are fewer. Under LSI and smoothness, Kinoshita and
Suzuki \cite{KinoshitaSuzuki2022} proved KL convergence for
variance-reduced versions of the algorithm in the finite-sum setting. For
SGLD itself, Das, Nagaraj and Raj \cite{DasNagarajRaj2023} used the
approximate Gaussianity of averaged oracle errors to prove a last-iterate KL
bound that is stable as the number of iterations grows. The leading
discretization term is of order $\lambda$, and the noise is assumed
sub-Gaussian with a scale that may grow linearly in the state. Li and Wang
\cite{LiWang2025} reached order $\lambda^2$ uniformly in time. They require
batch drifts that are Lipschitz to first and second order uniformly in the
batch, a uniformly bounded batch error and a warm start. The present
article lies between these results. It gives order $\lambda$ for a Lipschitz
mean drift and order $\lambda^2$, up to a logarithm, under
Assumption~\ref{ass:lap}. In both cases the oracle error
needs only centring and a fourth moment of linear growth, with no
regularity in the state.

\paragraph{Tamed schemes for superlinear gradients.}
When $\nabla u$ grows superlinearly, the Euler scheme can diverge
\cite{HutzenthalerJentzenKloeden2011}, and tamed schemes replace the drift by
one controlled by the step size
\cite{HutzenthalerJentzenKloeden2012,Sabanis2013}. For sampling with full
gradients this idea leads to TULA \cite{BrosseDurmusMoulinesSabanis2019} and
to KL bounds under functional inequalities
\cite{LytrasSabanis2025,LytrasMertikopoulos2024,LytrasSabanisZhang2025,LytrasNtousis2026}.
For stochastic gradients, the TUSLA algorithm has Wasserstein and excess-risk
guarantees \cite{LovasEtAl2023,LimNeufeldSabanisZhang2023}. This regime lies
outside Assumption~\ref{ass:lipschitz} and is not treated here.

\section{Summary of contributions}

\paragraph{From one step to a finite time interval.}
For a centred perturbation $W$ independent of $G_s\sim\mathcal N(0,sI_d)$,
we prove
\[
 \KL(\Law(G_s+W)\|\Law(G_s))\le\frac{\E\norm W^4}{4s^2}.
\]
Taking $W=-\lambda Z(x,\omega)$ and $s=2\lambda/\beta$ gives a local
entropy cost of at most $\beta^2\lambda^2\E_\omega\norm Z^4/16$
relative to the full-gradient Euler step. To compare with the diffusion
itself, we use a weak triangle inequality and bound the order-two
R\'enyi divergence of the full-gradient Euler law relative to the diffusion.
Summing the resulting entropy costs gives a bound of order
$d^2\lambda^2N$, up to the factor $(1+N\lambda)^4\Lambda_N$ with
$\Lambda_N$ explicit in \eqref{eq:MN}, without differentiability of $h$
(Theorem~\ref{thm:lip}).
Under the vector Laplacian condition in
Assumption~\ref{ass:lap}, we combine a local transport estimate,
which follows from our entropy bound and Talagrand's inequality, with
the shifted composition method of Altschuler and Chewi \cite{klframework}. The resulting KL bound is
of order $d^2\lambda^2(1+N\lambda+\log N)$, up to the same factor
(Theorem~\ref{thm:main}). For convex potentials, nonexpansiveness
allows us to change the starting law of the reference diffusion at
a cost proportional to the squared initial Wasserstein distance
divided by $T$ (Theorems~\ref{thm:cvx-main} and \ref{thm:cvx-sampling}).

\paragraph{Sampling and optimization.}
Under LSI we condition on the initial point and let the diffusion
evolve for a short time before applying hypercontractivity. This
permits deterministic initialization. For convex potentials we
instead start the reference diffusion at equilibrium. A Poincar\'e
inequality improves the rate when the initial density relative to
equilibrium is square integrable. Finally,
Theorems~\ref{thm:cvx-risk} and \ref{thm:diss-risk} convert
last-iterate entropy into excess risk. For a dissipative gradient,
we control the ratio of two normalizing constants by estimating
the second moment of the Gibbs law at inverse temperature $\beta/2$.
Only the latter excess-risk result uses dissipativity.

Table~\ref{tab:prior} compares the number of steps needed to sample
from the target. The two accuracy criteria lead to different powers
of $\varepsilon$, even for the same algorithm.

\begin{table}[htbp]
\centering\small
\caption{Last-iterate sampling from the target. Each column gives sufficient
iterations up to logarithmic factors for error at most $\varepsilon$ in
the indicated metric. A dash means no rate in that metric is used here.}
\label{tab:prior}
\renewcommand{\arraystretch}{1.27}
\setlength{\tabcolsep}{4pt}
\begin{tabular}{@{}>{\raggedright\arraybackslash}p{.225\linewidth}>{\raggedright\arraybackslash}p{.355\linewidth}cc@{}}
\hline
Work  & Selected conditions & KL & $W_2$\\\hline
Das et al.\ \cite[Thm.~5]{DasNagarajRaj2023}, SGLD &
LSI, smooth potential, sub-Gaussian noise with linear growth,
fourth-moment control, $B=1$ &
$d^2/\varepsilon$ & $d^2/\varepsilon^2$\\
Das et al.\ \cite[Thm.~5]{DasNagarajRaj2023}, SGLD &
Same setting, $B\asymp\sqrt d$ &
$d/\varepsilon$ & $d/\varepsilon^2$\\
Li and Wang \cite[Cor.~5.2]{LiWang2025}, SGLD &
LSI, regular batch drifts, bounded errors, warm start &
--- & $\sqrt d/\varepsilon$\\
Paulin and Whalley \cite[Prop.~1, Thm.~1]{PaulinWhalley2026}, SGLD &
Strong convexity, smoothness, mean-square Lipschitz noise &
--- & $D_4/\varepsilon$\\
Paulin and Whalley \cite[Prop.~2.14, Thm.~2.15, Cor.~2.16]{PaulinWhalleyConvolution2026}, SG-UBU &
Strong convexity, smoothness, mean-square Lipschitz noise, suitable friction &
--- & $D_4/\varepsilon$\\\hline
This work, SGLD & LSI, A1--A4, finite initial fourth moment &
$d^2/\varepsilon$ & $d^2/\varepsilon^2$\\
This work, SGLD & LSI, A1--A4 and A7, same initialization &
$d/\sqrt{\varepsilon}$ & $d/\varepsilon$\\
This work, SGLD & Convex, A1--A4 and A6 &
$d^4/\varepsilon^3$ & ---\\
This work, SGLD & Convex, A1--A4, A6 and A7 &
$d^{5/2}/\varepsilon^{5/2}$ & ---\\
This work, SGLD & Convex, $L^2$ warm start, A1--A4 and A6 &
$d^2/\varepsilon$ & ---\\
This work, SGLD & Convex, $L^2$ warm start, A1--A4, A6 and A7 &
$d/\sqrt{\varepsilon}$ & ---\\\hline
\end{tabular}

\smallskip\raggedright\footnotesize
The KL column uses $\KL(\nu_N\|\pi_\beta)$ directly. Under LSI,
$W_2^2\le 2\KL/\rho$, so KL tolerance $\rho\varepsilon^2/2$
suffices for $W_2$ tolerance $\varepsilon$. We hold conditioning
parameters fixed. For our rows, the scaling assumptions and logarithmic
factors appear in Theorems~\ref{thm:lsi}--\ref{thm:cvx-sampling} and
Corollaries~\ref{cor:cvx-warm}--\ref{cor:lip}.

\smallskip
For Das et al., initial KL is $O(d)$ and the step-size error is
$O(\lambda(d+d/B+d^2/B^2))$. Each step uses $B$ individual gradients.
Thus $B\asymp\sqrt d$ costs $\widetilde O(d^{3/2}/\varepsilon)$
individual gradients in KL. Our counts use one draw of $H$ per step.

\smallskip
For Paulin and Whalley, $D_4=\sqrt d+\sigma_4^2$, where $\sigma_4$
is the $L^4$ norm of the gradient error under the target and oracle
randomness. Combining contraction with bias $O(\lambda D_4)$ gives
the displayed counts for polynomial initial distances. SG-UBU uses
weighted phase-space $W_2$, which controls position $W_2$ up to
a fixed factor. Reference numbering follows the preprint versions.
\end{table}

\section{Setting and assumptions}\label{sec:assumptions}

Let $u:\R^d\to\R$ be continuously differentiable and put $h:=\nabla u$
throughout. For $\beta>0$ and step size $\lambda>0$, consider
\begin{align}
 dX_t&=-h(X_t)\,dt+\sqrt{2/\beta}\,dB_t,
 &X_0&\sim\mu_0,\label{eq:sde}\\
 Y_{k+1}
 &=Y_k-\lambda H(Y_k,\omega_{k+1})
       +\sqrt{2\lambda/\beta}\,G_{k+1},
 &Y_0&\sim\mu_0.\label{eq:sgld}
\end{align}
Let $P_t$ be the diffusion semigroup, $P=P_\lambda$, and
$\widehat P$ the SGLD kernel. Put $\nu_k=\mu_0\widehat P^k$.
All vector norms are Euclidean. We use the operator norm for matrices
unless specified otherwise. For probability measures $\nu,\mu$, we
write
\[
 \KL(\nu\|\mu)=\int\log(d\nu/d\mu)\,d\nu
\]
when $\nu\ll\mu$, and $+\infty$ otherwise.
We write $\mathcal P_2(\R^d)$ for the probability measures with
finite second moment, and $\mathcal C(\mu,\nu)$ for the set of
probability couplings of $\mu$ and $\nu$. The quadratic
Wasserstein distance is defined by
\[
 W_2^2(\mu,\nu)=
 \inf_{\pi\in\mathcal C(\mu,\nu)}
 \int_{\R^d\times\R^d}\norm{x-y}^2\,\pi(dx,dy).
\]
\subsection{Assumptions}
\begin{assumption}[Global Lipschitz continuity]\label{ass:lipschitz}
For some $L>0$, $\norm{h(x)-h(y)}\le L\norm{x-y}$ for all $x,y$.
\end{assumption}

\begin{assumption}[Unbiased stochastic gradient]\label{ass:unbiased}
The map $H(x,\omega)=h(x)+Z(x,\omega)$ is jointly measurable and
$\E_\omega Z(x,\omega)=0$ for every $x$. The $\omega_k$ are i.i.d.,
the $G_k$ are i.i.d.\ standard Gaussian vectors, and the two
sequences and the initial state are mutually independent.
\end{assumption}

\begin{assumption}[Fourth-moment growth]\label{ass:fourth}
For some $C_Z\ge0$,
$\E_\omega\norm{Z(x,\omega)}^4\le C_Z(1+\norm{x}^4)$
for every $x$.
\end{assumption}

\begin{assumption}[Initial moment]\label{ass:initial}
$M_0:=\int\norm{x}^4\,\mu_0(dx)<\infty$.
\end{assumption}

\begin{assumption}[Lower bound]\label{ass:below}
The potential $u$ is bounded below, that is, $u_*:=\inf u>-\infty$.
\end{assumption}

A1--A4 are common to both analyses. A5 is used only for the explicit
finite-horizon moment bound. Under A1 it holds automatically when the
Gibbs density is integrable, as shown in the proof of
Theorem~\ref{thm:lsi}. A6 is convexity, and A7 is the additional
regularity used in the faster bounds. Neither A6 nor A7 implies the other.

\begin{assumption}[Convexity]\label{ass:convex}
The potential $u$ is convex.
\end{assumption}

\begin{assumption}[Vector Laplacian growth]\label{ass:lap}
The distributional Laplacian of $h$ is represented by a locally
integrable vector field $g$. That is, for each scalar
$\varphi\in C_c^\infty(\R^d)$,
\[
 \int h(x)\Delta\varphi(x)\,dx=\int g(x)\varphi(x)\,dx.
\]
Writing $\Delta h=g$, we assume for almost every $x$ that
\[
 \norm{\Delta h(x)}\le C_\Delta(d+\norm{h(x)}^2).
\]
The constant $C_\Delta$ is independent of $d$ in the dimension estimates.

\end{assumption}

Since $h=\nabla u$, the weak Laplacian is $\nabla\Delta u$ in the
sense of distributions. When $h$ is twice continuously differentiable,
$\Delta h=\sum_{i=1}^d\partial_{ii}h$. The weak formulation ensures
that mollification preserves the bound up to a vanishing error.
A pointwise bound on classical derivatives only where they exist
could miss a singular part of the Laplacian.

More generally, for a smooth separable potential $u(x)=\sum_i u_i(x_i)$
with $|u_i^{(3)}|\le K(1+|u_i'|^2)$ uniformly in $i$, we have
$\norm{\Delta h}\le K(\sqrt d+\norm h^2)$ by the triangle inequality.
This example allows unbounded third derivatives.

\section{Main results}\label{sec:main-results}
\subsection{Connecting the Euler scheme with SGLD}
\begin{lemma}[Gaussian convolution inequality for KL divergence]\label{lem:convolution}
Let $W$ be an $\R^d$-valued centred random vector with
$M_4:=\E\norm{W}^4<\infty$, and let $G\sim\mathcal N(0,I_d)$
be independent of $W$. For $s>0$, denote by $g_s$ the law
$\mathcal N(0,sI_d)$ and by $p_s$ the law of $W+\sqrt{s}G$.
Then
\begin{equation}\label{eq:kl}
 \KL(p_s\|g_s)\le \frac{M_4}{4s^2}.
\end{equation}
By Talagrand's Gaussian transportation inequality,
\begin{equation}\label{eq:w2}
 W_2(p_s,g_s)\le\frac{\sqrt{M_4}}{\sqrt{2s}}.
\end{equation}
\end{lemma}
\begin{remark}
    The Wasserstein bound was proved in \cite[Theorem~G.3]{PaulinWhalleyConvolution2026} with a constant improved by a factor $\sqrt{2}$. However, we prove it here as a direct consequence of our KL result.
\end{remark}
\subsection{Finite-time KL discretization}

Let $T=N\lambda$, where $N\ge1$. In both cases we use
\begin{equation}\label{eq:cvx-step}
 \lambda\le\lambda_{\max}:=\min\{1,\log(2)/L\}.
\end{equation}
For $S_*,W_*,B_*$ in \eqref{eq:averaged-local}, take any finite bound
$M\ge\max_{k\le N}\E\norm{Y_k}^4$ in \eqref{eq:moment-averages}.
Under A5 one may take $M=M_N$, where, with
$\bar b_0=\norm{u(Y_0)-u_*}_{L^2}+1+\sqrt{M_0}$,
\begin{equation}\label{eq:MN}
\begin{aligned}
 \Lambda_N&=\exp\bigl(6(L+2)\sqrt{C_Z}\,\lambda^2N(1+N\lambda)\bigr),\\
 M_N&=e^{16}(1+N\lambda)^2\Lambda_N
 \left(\bar b_0+\frac{6(L+2)\sqrt{d(d+2)}}{\beta}N\lambda\right)^2 .
\end{aligned}
\end{equation}
This is proved in Section~\ref{sec:moments}. Throughout,
$C_{\rm sh}\ge1$ denotes a sufficiently large universal numerical
constant supplied by the shift-optimization lemma
\cite[Lemma~B.6, arXiv version v1]{klframework}.
For all dimension-dependent rates below, fix $\beta>0$ and assume
\begin{equation}\label{eq:scaling}
 L,C_Z=O(1),\qquad \norm{h(0)}=O(\sqrt d),\qquad M_0=O(d^2),
 \qquad C_\Delta=O(1)\ \text{when A7 is used}.
\end{equation}
These conditions concern only the asymptotic rates. The explicit
inequalities retain the original parameter dependence.
In the statements below, $C,c>0$ denote constants that do not depend on
$d$, $N$ or $\lambda$ and may change from line to line.
Write $\ell_d=1+\log(d/\varepsilon)$ for $0<\varepsilon<1$.

\begin{theorem}[KL discretization without A7]\label{thm:lip}
Assume A1--A4 and $0<\lambda\le\lambda_{\max}$. Let $B_*$ be
computed from any valid fourth-moment bound $M$ as above. Then
\begin{equation}\label{eq:lip}
 \KL(\nu_N\|\mu_0P_T)
 \le \sum_{k=0}^{N-1}\E b_\lambda(Y_k)^2
 \le \lambda T B_*^2 ,
\end{equation}
where $b_\lambda$ is defined in \eqref{eq:b}. Under \eqref{eq:scaling},
A5 and $u(0)-u_*=O(d)$,
\begin{equation}\label{eq:lip-N}
 \KL(\nu_N\|\mu_0P_T)\le Cd^2\lambda^2N(1+N\lambda)^4\Lambda_N .
\end{equation}
If A6 also holds, then for
every $\xi\in\mathcal P_2(\R^d)$,
\begin{equation}\label{eq:lip-ref}
 \KL(\nu_N\|\xi P_T)
 \le \lambda T B_*^2+\frac{\beta}{2T}W_2^2(\mu_0,\xi).
\end{equation}
\end{theorem}

\begin{theorem}[KL discretization]\label{thm:main}
Assume A1--A4 and A7 and $0<\lambda\le\lambda_{\max}$. Let
$\gamma=e^{L\lambda}-1$. Then
\begin{equation}\label{eq:main}
\begin{aligned}
 \KL(\nu_N\|\mu_0P_T)
 &\le \mathcal D_{\lambda,N}\\
 &:=\lambda^2\left\{B_*^2+
 C_{\rm sh}\beta(1+L\lambda)^2
 \left[
   (\gamma N+1+\log N)S_*^2
   +T\left(W_*+\frac{\gamma S_*}{\sqrt\lambda}\right)^2
 \right]\right\}.
\end{aligned}
\end{equation}
Under \eqref{eq:scaling}, A5 and $u(0)-u_*=O(d)$, with $M=M_N$,
\begin{equation}\label{eq:main-N}
 \mathcal D_{\lambda,N}\le
 Cd^2\lambda^2(1+N\lambda)^4(1+N\lambda+\log N)\Lambda_N .
\end{equation}

\end{theorem}

\begin{theorem}[Convex KL discretization]\label{thm:cvx-main}
Assume A1--A4, A6 and A7 and $0<\lambda\le\lambda_{\max}$. Then
\begin{equation}\label{eq:cvx-main}
\begin{aligned}
 \KL(\nu_N\|\mu_0P_T)
 &\le \mathcal D^{\rm cvx}_{\lambda,N}\\
 &:=\lambda^2\left\{B_*^2+
 C_{\rm sh}\beta(1+L\lambda)^2\left[
 (1+\log N)S_*^2+T(W_*+L\sqrt\lambda S_*)^2
 \right]\right\}.
\end{aligned}
\end{equation}
Under \eqref{eq:scaling}, A5 and $u(0)-u_*=O(d)$, with $M=M_N$, the
quantity $\mathcal D^{\rm cvx}_{\lambda,N}$ also satisfies the bound
\eqref{eq:main-N}.

\end{theorem}

\subsection{Sampling in KL divergence}

When the Gibbs density is integrable, denote its
normalized law by $\pi_\beta$. We use the convention
\[
 R_2(\mu\|\pi_\beta)=\log\int(d\mu/d\pi_\beta)^2\,d\pi_\beta,
\]
with value $+\infty$ if $\mu$ has no square-integrable density.

For $s>0$ define
\[
 m_2(\mu)=\int\norm{x}^2\,\mu(dx),\qquad
 c_s=\frac{\beta(1+Ls)^2}{2s},\qquad
 J_s=4c_s\bigl(m_2(\mu_0)+m_2(\pi_\beta)\bigr).
\]

\begin{theorem}[Sampling under LSI from a finite fourth moment]\label{thm:lsi}
Suppose the hypotheses of Theorem~\ref{thm:main} hold
and the Gibbs density is integrable. Suppose $\pi_\beta$ satisfies
\[
 \Ent_{\pi_\beta}(f^2)
 \le \frac{2}{\rho}\int\norm{\nabla f}^2\,d\pi_\beta
\]
for some $\rho>0$. For any $0<s\le T$,
\begin{equation}\label{eq:lsi-sampling}
 \KL(\nu_N\|\pi_\beta)
 \le 2\mathcal D_{\lambda,N}
       +J_s e^{-2\rho(T-s)/\beta}.
\end{equation}
This holds for every initial law satisfying A4, including a point mass.
The time $s$ is used only in the proof and need not be a grid point.
Under \eqref{eq:scaling}, if $\rho^{-1}=O(1)$,
$m_2(\pi_\beta)=O(d)$ and $\|u(Y_0)-\inf u\|_{L^2}=O(d)$,
then for $N\lambda\ge1$
\begin{equation}\label{eq:lsi-N}
 \KL(\nu_N\|\pi_\beta)
 \le Cd^2\lambda^2(1+N\lambda)^4(1+N\lambda+\log N)\Lambda_N
 +Cd\,e^{-2\rho(N\lambda-1)/\beta},
\end{equation}
and $\KL(\nu_N\|\pi_\beta)\le\varepsilon$ is attained in
\[
 N=O\left(d\varepsilon^{-1/2}\ell_d^{7/2}\right)
 \quad\text{iterations}.
\]

\end{theorem}

\begin{theorem}[Convex sampling]\label{thm:cvx-sampling}
Suppose the hypotheses of Theorem~\ref{thm:cvx-main} hold and
$\pi_\beta$ is normalizable. Then
\begin{equation}\label{eq:cvx-sampling}
 \KL(\nu_N\|\pi_\beta)
 \le \mathcal D^{\rm cvx}_{\lambda,N}
   +\frac{C_{\rm sh}\beta(1+L\lambda)^2}{T} W_2^2(\mu_0,\pi_\beta).
\end{equation}
Under
\eqref{eq:scaling}, if $\int\norm{x}^4\,\pi_\beta(dx)=O(d^2)$
and $\sqrt d\,\lambda^2\le1$, then
\begin{equation}\label{eq:cvx-N}
 \KL(\nu_N\|\pi_\beta)
 \le Cd^2\lambda^2(1+N\lambda+\log N)\,e^{c\sqrt d\,\lambda^2N}
 +\frac{Cd}{N\lambda},
\end{equation}
and KL accuracy $\varepsilon$ is attained in
\[
 N=O\left(d^{5/2}\varepsilon^{-5/2}\right)
 \quad\text{iterations}.
\]
This includes point-mass initialization satisfying \eqref{eq:scaling}.

\end{theorem}

\begin{corollary}[Convex sampling from an $L^2$ warm start]
\label{cor:cvx-warm}
Under the hypotheses of Theorem~\ref{thm:cvx-sampling}, let
$R_2^0=R_2(\mu_0\|\pi_\beta)<\infty$. Let $\kappa>0$ be a
Poincaré constant in the convention
$\Var_{\pi_\beta}(f)\le\kappa^{-1}\int\norm{\nabla f}^2\,d\pi_\beta$.
Such a constant exists for the log-concave law $\pi_\beta$
\cite{Bobkov1999}. Then
\begin{equation}\label{eq:cvx-warm}
 \KL(\nu_N\|\pi_\beta)
 \le 2\mathcal D^{\rm cvx}_{\lambda,N}
 +\log\bigl(1+e^{-2\kappa T/\beta}(e^{R_2^0}-1)\bigr).
\end{equation}
Under the scaling and target moment conditions of
Theorem~\ref{thm:cvx-sampling}, if $R_2^0,\kappa^{-1}=O(1)$
and $\sqrt d\,\lambda^2\le1$, then
\begin{equation}\label{eq:warm-N}
 \KL(\nu_N\|\pi_\beta)
 \le Cd^2\lambda^2(1+N\lambda+\log N)\,e^{c\sqrt d\,\lambda^2N}
 +Ce^{-2\kappa N\lambda/\beta},
\end{equation}
and KL accuracy $\varepsilon$ is attained in
\[
 N=O\left(d\varepsilon^{-1/2}\ell_d^{3/2}\right)
 \quad\text{iterations}.
\]

\end{corollary}

\begin{corollary}[Sampling without A7]\label{cor:lip}
Assume A1--A4, $0<\lambda\le\lambda_{\max}$ and
normalizability of $\pi_\beta$. The iteration counts use \eqref{eq:scaling}.

\begin{enumerate}
\item Under the LSI in Theorem~\ref{thm:lsi}, for any $0<s\le T$
and every initial law satisfying A4,
\[
 \KL(\nu_N\|\pi_\beta)
 \le 2\lambda T B_*^2+J_s e^{-2\rho(T-s)/\beta}.
\]
If $\rho^{-1}=O(1)$, $m_2(\pi_\beta)=O(d)$ and
$\|u(Y_0)-\inf u\|_{L^2}=O(d)$, then for $N\lambda\ge1$
\begin{equation}\label{eq:lsi-lip-N}
 \KL(\nu_N\|\pi_\beta)
 \le Cd^2\lambda^2N(1+N\lambda)^4\Lambda_N
 +Cd\,e^{-2\rho(N\lambda-1)/\beta},
\end{equation}
and KL accuracy $\varepsilon$ is attained in $N=O(d^2\varepsilon^{-1}\ell_d^6)$ iterations.

\item Under A6, for any initial law satisfying A4,
\[
 \KL(\nu_N\|\pi_\beta)
 \le \lambda T B_*^2+\frac{\beta}{2T}W_2^2(\mu_0,\pi_\beta).
\]
If $\int\norm{x}^4\,\pi_\beta(dx)=O(d^2)$, then
\begin{equation}\label{eq:cvx-lip-N}
 \KL(\nu_N\|\pi_\beta)
 \le Cd^2\lambda^2N\,e^{c\lambda^{3/2}N}+\frac{Cd}{N\lambda},
\end{equation}
and KL accuracy $\varepsilon$ is attained in $N=O(d^4\varepsilon^{-3})$ iterations.
If also $R_2^0=R_2(\mu_0\|\pi_\beta)<\infty$, the Poincaré inequality in

Corollary~\ref{cor:cvx-warm} gives
\[
 \KL(\nu_N\|\pi_\beta)
 \le 2\lambda T B_*^2+
 \log\left(1+e^{-2\kappa T/\beta}(e^{R_2^0}-1)\right).
\]
When $R_2^0,\kappa^{-1}=O(1)$, under the same moment scaling,
\begin{equation}\label{eq:warm-lip-N}
 \KL(\nu_N\|\pi_\beta)
 \le Cd^2\lambda^2N\,e^{c\lambda^{3/2}N}+Ce^{-2\kappa N\lambda/\beta},
\end{equation}
and $N=O(d^2\varepsilon^{-1}\ell_d^2)$ iterations suffice.
\end{enumerate}
\end{corollary}

For all these sampling bounds, Pinsker's inequality gives
$\norm{\nu_N-\pi_\beta}_{\rm TV}\le
\sqrt{\KL(\nu_N\|\pi_\beta)/2}$, where total variation is the
supremum of the probability difference over measurable sets.

\subsection{Excess risk}

\begin{theorem}[Convex excess risk]\label{thm:cvx-risk}
If $u$ is convex and $\pi_\beta$ is normalizable, then $u$ attains
its minimum $u^*$. For every $s\in(0,1)$,
\[
 \E u(Y_N)-u^*
 \le \frac{\KL(\nu_N\|\pi_\beta)+d\log\bigl(1/(1-s)\bigr)}{s\beta}.
\]
In particular, $s=1/2$ gives
$2\KL(\nu_N\|\pi_\beta)/\beta+2d\log(2)/\beta$.
\end{theorem}

\begin{theorem}[Excess risk under dissipativity]\label{thm:diss-risk}
Assume A1 and suppose that for some $m>0$ and $b\ge0$,
\begin{equation}\label{eq:diss-risk}
 \ip{x}{h(x)}\ge m\norm x^2-b\qquad (x\in\R^d).
\end{equation}
Then $u$ attains its minimum $u^*$ and $\pi_\beta$ is normalizable
for every $\beta>0$. For every $N\ge1$,
\begin{equation}\label{eq:risk-d}
 \E u(Y_N)-u^*
 \le \frac{2}{\beta}\KL(\nu_N\|\pi_\beta)
 +\frac{d}{\beta}\log\left[\frac{eL}{m}
             \left(2+\frac{\beta b}{d}\right)\right].
\end{equation}
In particular, if $\KL(\nu_N\|\pi_\beta)\le\varepsilon$,
$b=O(d)$, $L/m=O(1)$ and $\beta\ge1$, the excess risk is
$O((\varepsilon+d(1+\log\beta))/\beta)$.

If the LSI of Theorem~\ref{thm:lsi} also holds, assume A2--A4 and
$0<\lambda\le\lambda_{\max}$. For $T=N\lambda$ and $0<s\le T$,
\begin{align*}
 \E u(Y_N)-u^*
 &\le \frac{4}{\beta}\mathcal E_{\lambda,N}
     +\frac{2J_s}{\beta}e^{-2\rho(T-s)/\beta}
     +\frac{d}{\beta}\log\left[\frac{eL}{m}
                 \left(2+\frac{\beta b}{d}\right)\right],\\
 \mathcal E_{\lambda,N}
 &=
 \begin{cases}
  \lambda T B_*^2,&\text{without A7},\\
  \mathcal D_{\lambda,N},&\text{with A7}.
 \end{cases}
\end{align*}
Here $m_2(\pi_\beta)$ in $J_s$ may be replaced by $(b+d/\beta)/m$.
The sampling constants, including $\rho$, may depend on $\beta$.
\end{theorem}
\section{Proof strategy and innovation}
The proof strategy can be summarized as follows:
\begin{itemize}
    \item We control moment bounds of the SGLD algorithm.
    \item We derive a $W_2$ and $KL$ result, between the SGLD and the respective Euler algorithm
    \item We use the $W_2$ result to obtain an improved local error estimate for the SGLD algortihm and the diffusion.
    \item By exploiting the $KL$ result we are able to obtain a cross-regularity bound of the form $\KL(\delta_x\widehat P\|\delta_yP)\le c'\norm{x-y}^2+b_\lambda(x)^2$.
    \item We proceed by using a similar local framework as the one in \cite{klframework} to get results concerning the distance from the algorithm to the SDE.
    \item For sampling under the LSI case, by making use of hypercontractivity we are able to improve on the KL framework and obtain a result for every initial law with a finite fourth moment, including a point mass, so no warm start is needed.
\end{itemize}
\section{Fourth-moment estimates}\label{sec:moments}

Write $h_0=\norm{h(0)}$, $q=\sqrt{C_Z}$ and $v=d/\beta$.
For any bound $M$ on $\E\norm{Y_k}^4$, convenient bounds on
the second and fourth moments of the drift and noise are
\begin{equation}\label{eq:moment-averages}
 H_2=(h_0+LM^{1/4})^2,\quad H_4=H_2^2,\qquad
 Z_2=q(1+\sqrt M),\quad Z_4=C_Z(1+M).
\end{equation}
These follow from Minkowski's inequality and Cauchy--Schwarz.

\newcommand{\n}[1]{\lVert #1\rVert}
\newcommand{\lp}[2]{\n{#1}_{L^{#2}}{}}

\setlength{\emergencystretch}{1em}

\begin{lemma}[Finite-horizon energy estimate]
Assume A1--A5.
Throughout take
\[
 0<\lambda\le\lambda_{\max},\qquad T=N\lambda,\quad
 H=1+T,\quad N\ge1.
\]

Set $U=u-u_*$, $D=L+2$, $q=\sqrt{C_Z}$ and
$g_d=\sqrt{d(d+2)}/\beta$. For the entire run use the same function
\[
 V(x)=U(x)+\frac{1+\n x^2}{H},\qquad b_0=\lp{V(Y_0)}2.
\]
Then
\begin{equation}\label{eq:energy}
 \boxed{\displaystyle
 \max_{0\le k\le N}\E\n{Y_k}^4
 \le H^2 e^{16+6Dq\lambda HT}\big(b_0+6Dg_dT\big)^2 .}
\end{equation}
\end{lemma}
\begin{proof}
\textit{Deterministic step.} Set $F=x-\lambda h(x)$. Smoothness gives
$U(F)\le U(x)-\lambda(1-L\lambda/2)\n{h(x)}^2$. The cross term in the squared
distance satisfies
\[
 -\frac{2\lambda}{H}\ip{x}{h(x)}
 \le\frac{8\lambda}{H^2}\n x^2+\frac{\lambda}{8}\n{h(x)}^2.
\]
Adding the two estimates shows that
\begin{align}
 V(F)&\le V(x)+\frac{8\lambda}{H^2}\n x^2
 -\lambda\left(\frac78-\frac{L\lambda}2-\frac{\lambda}{H}\right)\n{h(x)}^2
 \le (1+8\lambda/H)V(x). \label{eq:descent}
\end{align}
The last bracket is positive, since $L\lambda\le\log2$ and
$\lambda\le\min\{1,T\}$ gives $\lambda/H\le1/2$.
The decrease of $U$ absorbs the cross term even when
$\ip{x}{h(x)}$ is negative. The factor $1/H$ keeps the accumulated
growth bounded since $T/H\le1$.
\noindent\textit{Centred perturbation.}
Condition on $Y_k=x$, and write $\E_x$ for the conditional expectation.
Let $W=-\lambda Z(x,\omega_{k+1})+\sqrt{2\lambda/\beta}\,G_{k+1}$ and
$w=(\E_x\n W^4)^{1/2}$. The function $V$ is nonnegative and
$D$-smooth. Applying the descent lemma at $z$ with step $1/D$ yields
\[
 0\le V(z-D^{-1}\nabla V(z))
 \le V(z)-\frac{\n{\nabla V(z)}^2}{2D}.
\]
Thus $\n{\nabla V(z)}^2\le2DV(z)$. The quadratic upper bound
\[
 0\le V(F+W)\le V(F)+\ip{\nabla V(F)}{W}+\tfrac D2\n W^2
\]
allows us to take conditional $L^2$ norms. Using Minkowski and
$\E_xW=0$ gives
\begin{align*}
 (\E_x V(F+W)^2)^{1/2}
 &\le\big(V(F)^2+\E_x\ip{\nabla V(F)}{W}^2\big)^{1/2}+Dw/2\\
 &\le\sqrt{V(F)^2+2DV(F)w}+Dw/2
 \le V(F)+3Dw/2 .
\end{align*}
Here $\E_x\n W^2\le w$. By Minkowski in $L^4$ and
$\E\n{G_1}^4=d(d+2)$,
\[
 w\le 2\lambda^2 q(1+\n x^2)+4\lambda g_d
 \le 2\lambda^2 qH V(x)+4\lambda g_d .
\]

\noindent\textit{From the energy to the fourth moment.}
Combining these inequalities with \eqref{eq:descent} gives
\[
 \big(\E[V(Y_{k+1})^2\mid Y_k]\big)^{1/2}
 \le (1+8\lambda/H+3Dq\lambda^2H)V(Y_k)+6D\lambda g_d .
\]
Take the $L^2$ norm over $Y_k$. By the tower property the left-hand
side has norm $b_{k+1}=\lp{V(Y_{k+1})}2$. Thus
\[
 b_{k+1}\le(1+8\lambda/H+3Dq\lambda^2H)b_k+6D\lambda g_d.
\]
Iteration gives $b_k\le e^{8+3Dq\lambda HT}(b_0+6Dg_dT)$ for $k\le N$.
Finally, the pointwise inequality $\n x^2\le HV(x)$ implies
\[
 \big(\E\n{Y_k}^4\big)^{1/2}
 =\lp{\n{Y_k}^2}2\le H\lp{V(Y_k)}2=Hb_k .
\]
Squaring proves \eqref{eq:energy}.
\end{proof}

By Minkowski's inequality $b_0\le\bar b_0$, so \eqref{eq:energy} with
$T=N\lambda$ gives $\max_{k\le N}\E\norm{Y_k}^4\le M_N$ for the bound
$M_N$ in \eqref{eq:MN}. Smoothness also gives
\[
 U(x)\le U(0)+h_0\norm x+\tfrac L2\norm x^2 .
\]
Hence $\bar b_0=O(d)$ under \eqref{eq:scaling} and $u(0)-u_*=O(d)$, and
\begin{equation}\label{eq:MN-order}
 M_N\le Cd^2(1+N\lambda)^4\Lambda_N .
\end{equation}

\section{Sharp Gaussian-convolution bounds}\label{sec:gaussian}

\newcommand{\Cov}{\operatorname{Cov}}
\newcommand{\mmse}{\operatorname{mmse}}

We next prove the entropy estimate used in the cross-regularity argument.

\begin{proof}[Proof of Lemma \ref{lem:convolution}]
\medskip
\noindent\textit{The MMSE estimate.}
For a signal-to-noise ratio $\gamma\ge0$, let
\[
 Y_\gamma=\sqrt\gamma W+G,\qquad
 m(\gamma)=\E\norm{W-\E[W\mid Y_\gamma]}^2,
 \qquad J(\gamma)=I(W;Y_\gamma),
\]
where mutual information is measured in nats. The vector I-MMSE
identity \cite{GuoShamaiVerdu2005} and its second-order version
\cite[Theorem~3.14, Eqs.~(3.22)--(3.23)]{PolyanskiyWu2025}
give, for $\gamma>0$,
\begin{equation}\label{eq:immse}
 J'(\gamma)=\frac12m(\gamma),\qquad
 m'(\gamma)=-\E\big\|\Cov(W\mid Y_\gamma)\big\|_{\mathrm F}^2.
\end{equation}
Here $\|\cdot\|_{\mathrm F}$ denotes the Frobenius norm. Since
conditional covariance matrices are positive semidefinite,
conditional Jensen's inequality implies
\begin{align*}
 \big\|\Cov(W\mid Y_\gamma)\big\|_{\mathrm F}^2
 &\le\big(\operatorname{tr}\Cov(W\mid Y_\gamma)\big)^2\\
 &\le \big(\E[\norm{W}^2\mid Y_\gamma]\big)^2
 \le \E[\norm{W}^4\mid Y_\gamma].
\end{align*}
Taking expectations yields
\begin{equation}\label{eq:mmse-derivative}
 0\le -m'(\gamma)\le M_4.
\end{equation}
By centring and orthogonality of conditional expectation,
\begin{equation}\label{eq:orthogonality}
 m(0)=\E\norm{W}^2,\qquad
 m(0)-m(\gamma)=\E\norm{\E[W\mid Y_\gamma]}^2.
\end{equation}

For completeness, continuity at $\gamma=0$ in
\eqref{eq:orthogonality} can be verified without boundedness of $W$.
Write $\varphi$ for the standard Gaussian density and
\[
 q_\gamma(y)=\E\varphi(y-\sqrt\gamma W),\qquad
 n_\gamma(y)=\E[W\varphi(y-\sqrt\gamma W)].
\]
Bayes' formula gives $a_\gamma(y):=\E[W\mid Y_\gamma=y]
=n_\gamma(y)/q_\gamma(y)$. By dominated convergence,
$q_\gamma(y)\to\varphi(y)>0$ and $n_\gamma(y)\to0$.
Moreover,
\[
 q_\gamma(y)\norm{a_\gamma(y)}^2
 \le\E[\norm{W}^2\varphi(y-\sqrt\gamma W)]
 \le\norm{\varphi}_\infty\E\norm{W}^2.
\]
This allows dominated convergence on every ball. For its complement,
conditional Jensen and Cauchy--Schwarz give, uniformly in
$0\le\gamma\le1$,
\[
 \E[\norm{a_\gamma(Y_\gamma)}^2\mathbf 1_{\{\norm{Y_\gamma}>R\}}]
 \le\sqrt{M_4}\sqrt{\mathbb P(\norm{Y_\gamma}>R)}
 \le\frac{\sqrt{M_4(d+\E\norm{W}^2)}}{R}.
\]
Thus $\E\norm{a_\gamma(Y_\gamma)}^2\to0$ as $\gamma\downarrow0$.
Integrating \eqref{eq:mmse-derivative} from zero and using
\eqref{eq:orthogonality} proves the key bound
\begin{equation}\label{eq:posterior}
 \boxed{\displaystyle
 \E\norm{\E[W\mid Y_\gamma]}^2
 =m(0)-m(\gamma)\le\gamma M_4.}
\end{equation}

\medskip
\noindent\textit{Relative entropy via I-MMSE.}
Put $X_s=W+\sqrt{s}G$. The chain rule for relative entropy gives
\begin{align*}
 \E\KL(\Law(X_s\mid W)\|g_s)
 &=I(W;X_s)+\KL(p_s\|g_s).
\end{align*}
Conditionally on $W=w$, the law of $X_s$ is $\mathcal N(w,sI_d)$.
The expected divergence on the left is therefore
$\E\norm{W}^2/(2s)$, which is finite. Thus
\[
 \KL(p_s\|g_s)=\frac{m(0)}{2s}-J(1/s).
\]
The mutual information at zero is zero. Its right continuity also
follows from $0\le J(\gamma)\le\gamma\E\norm{W}^2/2$ by the same
relative-entropy chain rule. Integrating the first identity in
\eqref{eq:immse} and using \eqref{eq:posterior}, we conclude that
\begin{align*}
 \KL(p_s\|g_s)
 &=\frac12\int_0^{1/s}\big(m(0)-m(\gamma)\big)\,d\gamma\\
 &\le\frac{M_4}{2}\int_0^{1/s}\gamma\,d\gamma
 =\frac{M_4}{4s^2}.
\end{align*}

\medskip
\noindent\textit{Wasserstein distance via Talagrand.}
The Gaussian $T_2$ inequality of Talagrand \cite{Talagrand1996},
rescaled to $g_s=\mathcal N(0,sI_d)$, states that
\[
 W_2^2(\nu,g_s)\le2s\KL(\nu\|g_s)
\]
for every probability law $\nu$ with finite second moment. Taking
$\nu=p_s$ and applying \eqref{eq:kl} yields
\[
 W_2^2(p_s,g_s)\le2s\frac{M_4}{4s^2}
 =\frac{M_4}{2s},
\]
which gives \eqref{eq:w2}.
\end{proof}

\begin{corollary}\label{cor:euler}
Let $Q_\lambda(x)=\mathcal N(x-\lambda h(x),2\lambda I_d/\beta)$
and $z_4(x)=\E_\omega\norm{Z(x,\omega)}^4$. Then
\[
 \KL(\widehat P(x,\cdot)\|Q_\lambda(x))
 \le\frac{\beta^2\lambda^2z_4(x)}{16},
 \qquad
 W_2(\widehat P(x,\cdot),Q_\lambda(x))
 \le\sqrt{\frac{\beta\lambda^3 z_4(x)}4}.
\]
\end{corollary}

\begin{proof}
Remove the common translation and apply Lemma~\ref{lem:convolution}, with $W=-\lambda Z(x,\omega)$ and $s=2\lambda/\beta$.
\end{proof}
\section{Local errors and kernel regularity}\label{sec:local}

Throughout this section, $0<\lambda\le\min\{1,\log(2)/L\}$.
Write $z_4(x)=\E_\omega\norm{Z(x,\omega)}^4$ and $v=d/\beta$.

\begin{lemma}[Synchronous coupling]\label{lem:sync}
Let $X^x$ and $X^y$ be two solutions of \eqref{eq:sde} driven by the
same Brownian motion, with initial points $x$ and $y$. Then
\begin{equation}\label{eq:sync}
 \norm{X_\lambda^x-X_\lambda^y}\le K\norm{x-y},\qquad
 \norm{X_\lambda^x-X_\lambda^y-(x-y)}\le\gamma\norm{x-y},
\end{equation}
where $K=e^{L\lambda}$ and $\gamma=e^{L\lambda}-1$. Under
Assumption~\ref{ass:convex}, one may instead take $K=1$ and
$\gamma=L\lambda$.
\end{lemma}
\begin{proof}
The difference of the synchronously coupled solutions satisfies
\[
 X_t^x-X_t^y=x-y-\int_0^t(h(X_s^x)-h(X_s^y))\,ds.
\]
By Lipschitz continuity and Gronwall's inequality,
$\norm{X_t^x-X_t^y}\le e^{Lt}\norm{x-y}$ almost surely. Therefore,
\[
 \norm{X_\lambda^x-X_\lambda^y-(x-y)}
 \le L\int_0^\lambda e^{Ls}\norm{x-y}\,ds
 =(e^{L\lambda}-1)\norm{x-y}.
\]
If $u$ is convex, monotonicity of $h$ gives
\[
 \frac{d}{dt}\norm{X_t^x-X_t^y}^2
 =-2\ip{X_t^x-X_t^y}{h(X_t^x)-h(X_t^y)}\le0
\]
for almost every $t$. Substituting
$\norm{X_t^x-X_t^y}\le\norm{x-y}$ into the integral bound gives
$\gamma=L\lambda$.
\end{proof}

\begin{lemma}[Brownian realization of the optimal Gaussian coupling]
\label{lem:brownian-optimal-coupling}
For fixed $x,y\in\R^d$, there is a coupling of an SGLD endpoint
$A_\lambda^x\sim\widehat P(x,\cdot)$ and synchronously coupled
diffusion endpoints $X_\lambda^x\sim P(x,\cdot)$,
$X_\lambda^y\sim P(y,\cdot)$ for which
\begin{equation}\label{eq:brownian-bound}
\begin{aligned}
 A_\lambda^x&=x-\lambda h(x)+V,\
 V\sim\Law(\sqrt{2\lambda/\beta}\,G-\lambda Z(x,\omega)),\
 U=\sqrt{2/\beta}\,B_\lambda
      \sim\mathcal N(0,2\lambda I_d/\beta),\\
 \E\norm{U-V}^2
 &=W_2^2(\Law(V),\Law(U))
 \le\frac{\beta\lambda^3}{4}z_4(x),
 \qquad \E(U-V)=0.
\end{aligned}
\end{equation}
\end{lemma}
\begin{proof}
Generate $G$ and $\omega$ independently and set
$V=\sqrt{2\lambda/\beta}\,G-\lambda Z(x,\omega)$.
Its law is a Gaussian mixture with a positive density and finite
second moment. Brenier's theorem gives an optimal quadratic transport
map from $\Law(V)$ to $\mathcal N(0,2\lambda I_d/\beta)$.
Let $U$ be the image of $V$ under this map. The transport bound
follows from Corollary~\ref{cor:euler}, and the centring follows
because both $U$ and $V$ have mean zero.

On an independent extension of the probability space take a standard
$d$-dimensional Brownian bridge $(b_t)_{0\le t\le\lambda}$ on
$[0,\lambda]$, independent of $(U,V)$. Define
\[
 B_t=\frac{t}{\lambda}\sqrt{\frac\beta2}\,U+b_t.
\]
This is a centred continuous Gaussian process with covariance
\[
 \E[B_sB_t^\top]
 =\frac{st}{\lambda}I_d+
 \left(\min\{s,t\}-\frac{st}{\lambda}\right)I_d
 =\min\{s,t\}I_d.
\]
Thus $B$ is standard Brownian motion in its natural filtration.
Moreover $\sqrt{2/\beta}\,B_\lambda=U$. Driving the two
diffusion solutions by this $B$ gives their correct marginal laws and
preserves the specified SGLD marginal. This establishes the claim.
\end{proof}

\begin{lemma}[Strong and weak local errors]\label{lem:local}
Assume A1--A4 and, for the weak estimate only, A7.
Let $A_\lambda^x$ and $X_\lambda^x$ be coupled as in
Lemma~\ref{lem:brownian-optimal-coupling}. Define
\[
 \mathcal E_s(x)=\lambda^{3/2}S(x),\qquad
 \mathcal E_w(x)=\lambda^2W(x),
\]
where, with $v=d/\beta$, we set
\[
 a_\lambda=2+16L^2\lambda^2,\qquad
 b_\lambda^{\rm loc}=32L^2v\lambda,\qquad
 Q(x)=a_\lambda\norm{h(x)}^2+b_\lambda^{\rm loc}.
\]
The local constants (with $W$ used only under A7) are
\begin{align}
 S(x)^2&=\frac{16}{3}L^2\lambda\norm{h(x)}^2+
                 16L^2v+\frac{\beta}{2}z_4(x),\label{eq:Sx}\\
 W(x)&=\tfrac12\left[L\sqrt{Q(x)}+\frac{C_\Delta}{\beta}(d+Q(x))\right].
       \label{eq:Wx}
\end{align}
Then
\[
 (\E\norm{A_\lambda^x-X_\lambda^x}^2)^{1/2}
 \le\mathcal E_s(x),\qquad
 \norm{\E(A_\lambda^x-X_\lambda^x)}
 \le\mathcal E_w(x).
\]
\end{lemma}
\begin{proof}
Put $R_\lambda(x)=\int_0^\lambda(h(X_t^x)-h(x))\,dt$.
The construction gives
\[
 X_\lambda^x-A_\lambda^x=U-V-R_\lambda(x),
 \qquad \E(U-V)=0.
\]
For $f(t)=(\E\norm{X_t^x-x}^2)^{1/2}$, Minkowski's inequality
and the SDE imply
\[
 f(t)\le t\norm{h(x)}+\sqrt{2vt}+L\int_0^t f(s)\,ds.
\]
The first two terms are nondecreasing in $t$, so Gronwall's
inequality and $e^{L\lambda}\le2$ give
\[
 f(t)\le e^{Lt}(t\norm{h(x)}+\sqrt{2vt}),\qquad
 f(t)^2\le8t^2\norm{h(x)}^2+16vt.
\]
By Cauchy--Schwarz,
\[
 \E\norm{R_\lambda(x)}^2
 \le L^2\lambda\int_0^\lambda f(t)^2\,dt
 \le\frac83 L^2\lambda^4\norm{h(x)}^2+8L^2v\lambda^3.
\]
Combining this with \eqref{eq:brownian-bound} and the inequality
$\norm{a+b}^2\le2\norm a^2+2\norm b^2$
proves \eqref{eq:Sx}.

For the weak error, the preceding estimate gives, for $s\le\lambda$,
\[
 \E\norm{h(X_s^x)}^2\le 2\norm{h(x)}^2+2L^2 f(s)^2\le Q(x).
\]
Under A7 let $h_\delta=h*\varphi_\delta$ for a nonnegative smooth
probability mollifier supported in the ball of radius $\delta$.
By A1, $\norm{Dh_\delta}_{\op}\le L$ and
$\norm{h_\delta-h}_\infty\le L\delta$. Since distributional
derivatives commute with convolution, A7 gives
\[
 \norm{\Delta h_\delta(z)}
 \le C_\Delta[d+(\norm{h(z)}+L\delta)^2].
\]
Apply It\^o's formula componentwise to $h_\delta$ along the original
diffusion. The stochastic integral has mean zero by the derivative
bound. Thus
\[
 \E[h_\delta(X_t^x)-h_\delta(x)]
 =\int_0^t\E[-Dh_\delta(X_s^x)h(X_s^x)
                +\beta^{-1}\Delta h_\delta(X_s^x)]\,ds.
\]
By Cauchy--Schwarz and the estimate for $Q(x)$, the norm of the
right-hand side is at most
\[
 t\left[L\sqrt{Q(x)}+\frac{C_\Delta}{\beta}
 \left(d+(\sqrt{Q(x)}+L\delta)^2\right)\right].
\]
Letting $\delta\downarrow0$ on both sides of this inequality and
integrating from $0$ to $\lambda$ gives
$\norm{\E R_\lambda(x)}\le\lambda^2W(x)$.
Since $\E(U-V)=0$, this proves the weak estimate in \eqref{eq:Wx}.

\end{proof}

\begin{lemma}[One-step Wasserstein recursion]\label{lem:local-recursion}
Under A1--A4 and A7, for $K,\gamma$ as in Lemma~\ref{lem:sync}, one has
\begin{equation}\label{eq:local-recursion}
\begin{aligned}
 W_2^2(\widehat P(x,\cdot),P(y,\cdot))
 &\le K^2\norm{x-y}^2+\mathcal E_s(x)^2\\
 &\quad+2(\mathcal E_w(x)+\gamma\mathcal E_s(x))\norm{x-y}
\end{aligned}
\end{equation}
for all $x,y\in\R^d$.
\end{lemma}
\begin{proof}
Use the coupling from Lemma~\ref{lem:brownian-optimal-coupling}
and put $\Delta=A_\lambda^x-X_\lambda^x$ and
$D=X_\lambda^x-X_\lambda^y$. Then
\begin{align*}
 W_2^2(\widehat P(x,\cdot),P(y,\cdot))
 &\le\E\norm{A_\lambda^x-X_\lambda^y}^2\\
 &=\E\norm\Delta^2+\E\norm D^2+2\E\ip{\Delta}{D}.
\end{align*}
The first two terms are bounded by $\mathcal E_s(x)^2$ and
$K^2\norm{x-y}^2$, respectively. For the cross term write
\[
 \E\ip{\Delta}{D}
 =\ip{\E\Delta}{x-y}
 +\E\ip{\Delta}{D-(x-y)}.
\]
The weak-error bound controls the first term by
$\mathcal E_w(x)\norm{x-y}$. By Cauchy--Schwarz and
\eqref{eq:sync}, the second term is at most
\begin{align*}
 (\E\norm\Delta^2)^{1/2}
 (\E\norm{D-(x-y)}^2)^{1/2}
 &\le\gamma\mathcal E_s(x)\norm{x-y}.
\end{align*}
Combining the three estimates proves the lemma. The separation of
the cross term is what permits the use of the weak local error
instead of the strong error in its leading contribution.
\end{proof}

For the next estimate let $\alpha=\sqrt{6/5}$ and define
\begin{equation}\label{eq:riccati-profile}
 f(u)=\frac{\alpha\tan(\alpha u+\arctan(1/\alpha))-1}{2},
 \qquad K_0=\max_{0\le u\le\log 2}\frac{f(u)}u .
\end{equation}
The quotient at zero is $f'(0)=11/10$. The first positive pole is
$\arctan(\alpha)/\alpha>\log 2$, so $K_0$ is a finite universal
constant. This choice allows us to retain the step range
\eqref{eq:cvx-step}.

\begin{lemma}[Regularity and cross-regularity]\label{lem:cross}
Assume A1--A3. For every $x,y\in\R^d$,
\begin{align}
 \KL(P(x,\cdot)\|P(y,\cdot))
 &\le c\norm{x-y}^2,\label{eq:regularity}\\
 \KL(\widehat P(x,\cdot)\|P(y,\cdot))
 &\le c'\norm{x-y}^2+b_\lambda(x)^2,
 \label{eq:cross-regularity}
\end{align}
where
\begin{align}
 c&=\frac{\beta(1+L\lambda)^2}{4\lambda},\qquad c'=2c,
 \label{eq:cc}\\
 b_\lambda(x)^2
 &=\lambda^2\left[
 K_0L^2d+\frac{10K_0^2\beta L^2\lambda}{3}
 (\norm{h(x)}^2+\E_\omega\norm{Z(x,\omega)}^2)
 +\frac{\beta^2}{4}z_4(x)\right].\label{eq:b}
\end{align}
\end{lemma}
\begin{proof}
Write $P_s^x=P_s(x,\cdot)$, $P^x=P_\lambda^x$ and
$\widehat P^x=\widehat P(x,\cdot)$. We first change the starting
point of the exact diffusion and then estimate the error at a common
starting point.

\medskip\noindent\textit{Harnack inequalities.}
For $s>0$ put $c_s=\beta(1+Ls)^2/(2s)$ as in the sampling bounds.
We claim that for bounded measurable $f$,
\begin{equation}\label{eq:power-harnack}
 (P_sf(x))^2\le P_s(f^2)(y)\exp(c_s\norm{x-y}^2).
\end{equation}
Indeed, drive $X^x$ by $B$ and set $D_t=X_t^x+(1-t/s)(y-x)$.
Then $D_0=y$, $D_s=X_s^x$ and the drift of $D$ is $-h(D_t)+u_t$,
where
\[
 u_t=h(D_t)-h(X_t^x)-(y-x)/s,\qquad
 \theta_t=\sqrt{\beta/2}\,u_t,\qquad
 \int_0^s\norm{\theta_t}^2dt\le c_s\norm{x-y}^2 .
\]
Under the probability measure with density
$Z_s=\exp(-\int_0^s\ip{\theta_t}{dB_t}
-\frac12\int_0^s\norm{\theta_t}^2dt)$, Girsanov's theorem makes
$D$ the reference diffusion from $y$. The deterministic energy bound
ensures that the exponential martingales for both signs have mean one.
Thus $\E Z_s^{-1}\le\exp(c_s\norm{x-y}^2)$ and Cauchy--Schwarz
applied to $Z_s^{1/2}f(D_s)$ and $Z_s^{-1/2}$ proves
\eqref{eq:power-harnack}. Jensen's inequality also gives, for bounded $g$,
\[
 P_sg(x)\le\log P_s(e^g)(y)+\E[-\log Z_s]
 \le\log P_s(e^g)(y)+\tfrac12 c_s\norm{x-y}^2 .
\]
Taking the supremum in the variational formula for entropy at
$s=\lambda$ proves \eqref{eq:regularity}, since $c_\lambda/2=c$.

By $L^2(P^y)$ duality, \eqref{eq:power-harnack} gives
$R_2(P^x\|P^y)\le c_\lambda\norm{x-y}^2$. The entropy comparison
\eqref{eq:entropy-comparison} therefore yields
\begin{equation}\label{eq:harnack-reduction}
 \KL(\widehat P^x\|P^y)
 \le 2\KL(\widehat P^x\|P^x)+2c\norm{x-y}^2 .
\end{equation}
It remains to show that the first term is at most $b_\lambda(x)^2$.

\medskip\noindent\textit{Weak triangle inequality at a common starting point.}
Insert the full-gradient Euler law $Q_\lambda(x)$ from
Corollary~\ref{cor:euler}. Applying \eqref{eq:entropy-comparison}
and then the Gaussian convolution estimate gives
\begin{equation}\label{eq:weak-euler}
\begin{aligned}
 \KL(\widehat P^x\|P^x)
 &\le 2\KL(\widehat P^x\|Q_\lambda(x))+R_2(Q_\lambda(x)\|P^x)\\
 &\le \frac{\beta^2\lambda^2}{8}z_4(x)+R_2(Q_\lambda(x)\|P^x).
\end{aligned}
\end{equation}
Only the KL term involves the oracle, so no exponential moment
of its error is needed.

\medskip\noindent\textit{R\'enyi divergence of Euler relative to the diffusion.}
We prove that throughout the range \eqref{eq:cvx-step},
\begin{equation}\label{eq:ren-euler}
 R_2(Q_\lambda(x)\|P^x)
 \le \frac{K_0}{2}dL^2\lambda^2+
 \frac{5K_0^2}{3}\beta L^2\lambda^3\norm{h(x)}^2 .
\end{equation}
Under the Euler path law let $F_t=x-th(x)+\sqrt{2/\beta}\,B_t$,
$U_t=\sqrt{\beta/2}(F_t-x)$, $m=\sqrt{\beta/2}\,h(x)$ and
$\theta_t=\sqrt{\beta/2}(h(F_t)-h(x))$. Then
$dU_t=-m\,dt+dB_t$ and $\norm{\theta_t}\le L\norm{U_t}$.
Write
\[
 Z_t=\exp\left(-\int_0^t\ip{\theta_s}{dB_s}
              -\frac12\int_0^t\norm{\theta_s}^2ds\right).
\]
Novikov's condition follows from Jensen's inequality, since
\[
 \E\exp\left(\tfrac12\int_0^\lambda\norm{\theta_t}^2dt\right)
 \le\lambda^{-1}\int_0^\lambda
 \E\exp\left(\tfrac12\lambda L^2\norm{B_t-tm}^2\right)dt<\infty
\]
by $\lambda L^2t\le(\log 2)^2<1$. Under the measure with density
$Z_\lambda$, $F$ solves the original SDE from $x$. Data processing
for the endpoint thus gives
$R_2(Q_\lambda(x)\|P^x)\le\log\E Z_\lambda^{-1}$.

To bound this inverse moment, let $a(s)=L f(Ls)$, with $f$ defined
in \eqref{eq:riccati-profile}, and set
\[
 b(s)=\int_0^s\left[d\,a(r)+10a(r)^2\norm m^2/L^2\right]dr,\qquad
 V(s,z)=\exp\big(a(s)\norm z^2+b(s)\big).
\]
Direct differentiation gives
$a'=2a^2+2La+11L^2/10$ and $a(0)=0$.
Apply It\^o's formula to $Z_t^{-1}V(\lambda-t,U_t)$.
Writing $a,b$ and their derivatives at $\lambda-t$ and $z=U_t$,
the drift divided by the process is
\[
 -a'\norm z^2-b'+da+2a^2\norm z^2+
 2a\ip{z}{\theta_t-m}+\norm{\theta_t}^2 .
\]
This is nonpositive by $\norm{\theta_t}\le L\norm z$ and
$2a\norm z\norm m\le L^2\norm z^2/10+10a^2\norm m^2/L^2$.
Hence the positive local supermartingale has expectation at most
its initial value. Since $V(0,z)=1$ and $a(s)\le K_0L^2s$,
\[
 \log\E Z_\lambda^{-1}\le b(\lambda)
 \le K_0dL^2\lambda^2/2+
 (10/3)K_0^2L^2\lambda^3\norm m^2 .
\]
This proves \eqref{eq:ren-euler}. Combining it with
\eqref{eq:weak-euler} and \eqref{eq:harnack-reduction} gives
\eqref{eq:cross-regularity} with \eqref{eq:b}.
The nonnegative second-moment term in \eqref{eq:b} is included
for the convex comparison below.
\end{proof}

\begin{proof}[Proof of Theorem~\ref{thm:lip}]
Apply the relative entropy chain rule to the two grid paths with
common initial law $\mu_0$ and kernels $\widehat P$ and $P$.
Projection onto the last coordinate and \eqref{eq:cross-regularity}
with $y=x$ give the first inequality in \eqref{eq:lip}. By
\eqref{eq:moment-averages} and \eqref{eq:b},
$\E b_\lambda(Y_k)^2\le\lambda^2B_*^2$ for every $k<N$.
Summing gives the second inequality. For \eqref{eq:lip-N} take $M=M_N$.
By \eqref{eq:averaged-local} and \eqref{eq:MN-order},
$B_*^2\le Cd^2(1+N\lambda)^4\Lambda_N$, and $\lambda T=\lambda^2N$.

For \eqref{eq:lip-ref}, couple $Y_0$ and $D_0\sim\xi$ optimally,
independently of all future noises. On each step, with elapsed time
$s\in[0,\lambda]$ and $Y_k=x$, interpolate by
$A_{k\lambda+s}=x-sh(x)-sZ+\sqrt{2/\beta}\,B_s$, with independent
fresh Brownian motion and oracle error $Z=Z(x,\omega_{k+1})$.
In the observation filtration enlarged by $D_0$, the conditional
mean $a_t$ of this error at $t=k\lambda+s$ equals its conditional
mean given $Y_k,A_t$, since the remaining bridge is independent.
Equation~\eqref{eq:posterior} with signal-to-noise ratio $\beta s/2$
gives $\E[\norm{a_t}^2\mid Y_k=x]\le(\beta s/2)z_4(x)$.
Subtracting the conditional drift yields a continuous martingale
of quadratic variation $(2/\beta)tI_d$. Thus for a Brownian motion $W$,
\[
 dA_t=(-h(A_t)+e_t)\,dt+\sqrt{2/\beta}\,dW_t,\qquad
 e_t=h(A_t)-h(Y_k)-a_t .
\]
Using $\E[\norm{A_t-x}^2\mid Y_k=x]
=s^2(\norm{h(x)}^2+\E\norm Z^2)+2ds/\beta$ and $K_0\ge1$ gives
\[
 \frac{\beta}{2}\E\int_{k\lambda}^{(k+1)\lambda}\norm{e_t}^2dt
 \le\beta\E\int_{k\lambda}^{(k+1)\lambda}
 (L^2\norm{A_t-Y_k}^2+\norm{a_t}^2)dt
 \le \E b_\lambda(Y_k)^2 .
\]

Drive $D$ by the same $W$ with drift $-h(D_t)+u_t$, where
\[
 u_t=e_t+\frac{A_t-D_t}{T-t},\qquad 0\le t<T .
\]
The difference $J_t=A_t-D_t$ solves a pathwise ODE on each compact
subinterval of $[0,T)$. Monotonicity of $h$ gives
\[
 \frac{d}{dt}\norm{J_t}^2
 =-2\ip{J_t}{h(A_t)-h(D_t)}-\frac{2\norm{J_t}^2}{T-t}
 \le-\frac{2\norm{J_t}^2}{T-t}.
\]
Thus $\norm{J_t}/(T-t)\le\norm{J_0}/T$ and $D_T=A_T$ by continuity.
Girsanov's entropy--energy inequality (stop the control at bounded
accumulated energy and use lower semicontinuity), conditional
on the initial pair and then averaged by joint convexity, yields
\[
 \KL(\nu_N\|\xi P_T)
 \le\frac{\beta}{4}\E\int_0^T\norm{u_t}^2dt
 \le\sum_{k<N}\E b_\lambda(Y_k)^2+
       \frac{\beta}{2T}\E\norm{J_0}^2 .
\]
This proves \eqref{eq:lip-ref} without differentiating $h$.
\end{proof}

\section{Shifted-composition proof of the KL bounds}
\label{sec:shifted}

Define the following constants, using $W$ only under A7.
\begin{equation}\label{eq:averaged-local}
\begin{aligned}
 S^2&=\frac{16}{3}L^2\lambda H_2+16L^2v+\frac{\beta}{2}Z_4,\\
 W&=\tfrac12\left[L\sqrt{a_\lambda H_2+b_\lambda^{\rm loc}}
 +\frac{C_\Delta}{\beta}\left(d+a_\lambda\sqrt{H_4}+b_\lambda^{\rm loc}\right)\right],\\
 B^2&=K_0L^2d+\frac{10K_0^2\beta L^2\lambda}{3}(H_2+Z_2)
                      +\frac{\beta^2}{4}Z_4.
\end{aligned}
\end{equation}
Indeed, $\norm{\sqrt{Q}}_{L^2(\nu_n)}^2\le a_\lambda H_2+b_\lambda^{\rm loc}$
and $\norm{Q}_{L^2(\nu_n)}\le a_\lambda\sqrt{H_4}+b_\lambda^{\rm loc}$.
Thus the weak error requires only a fourth moment.
We use $(S_*,W_*,B_*)$ for the values obtained by inserting the
chosen bound $M$ into \eqref{eq:moment-averages}. Set
\[
 A_0(x)=\mathcal E_s(x),\qquad
 A_1(x)=\mathcal E_w(x)+\gamma\mathcal E_s(x).
\]
Equations \eqref{eq:Sx}, \eqref{eq:Wx} and \eqref{eq:b}, the
moment bounds, and Minkowski's inequality show that, uniformly for
$0\le n<N$,
\begin{equation}\label{eq:shift-averages}
\begin{aligned}
 \norm{A_0}_{L^2(\nu_n)}&\le a_0:=\lambda^{3/2}S,\\
 \norm{A_1}_{L^2(\nu_n)}&\le a_1:=\lambda^2W+
                  \gamma\lambda^{3/2}S,\\
 \norm{b_\lambda}_{L^2(\nu_n)}&\le\bar b:=\lambda B.
\end{aligned}
\end{equation}

\subsection{The shifted decomposition rule}

We give the entropy decomposition in the Markov-kernel form of the
shifted chain rule of Altschuler and Chewi
\cite[Section~3.1]{klframework}, following the auxiliary-law approach
of \cite[Sections~5.2--5.4]{LytrasNtousis2026}.

\begin{lemma}[Shifted chain rule]\label{lem:shifted-chain}
Let $P,Q$ be Markov kernels on $\R^d$ and let $\mu,\mu',\nu$
be probability measures on $\R^d$. For every coupling
$\pi\in\mathcal C(\mu,\mu')$,
\begin{equation}\label{eq:shifted-chain}
\begin{aligned}
 \KL(\mu Q\|\nu P)
 &\le\KL(\mu'\|\nu)\\
 &\quad+\int_{\R^d\times\R^d}
 \KL(Q(x,\cdot)\|P(y,\cdot))\,\pi(dx,dy).
\end{aligned}
\end{equation}
In particular, one may take the infimum of the integral over
$\mathcal C(\mu,\mu')$.
\end{lemma}
\begin{proof}
Disintegrate $\pi(dx,dy)=\pi_y(dx)\mu'(dy)$, which is possible on
$\R^d$. Define a Markov kernel by
\[
 \widetilde Q(y,A)=\int_{\R^d}Q(x,A)\,\pi_y(dx).
\]
The first marginal of $\pi$ is $\mu$, hence for every Borel set $A$,
\[
 (\mu'\widetilde Q)(A)
 =\int Q(x,A)\,\pi(dx,dy)=\int Q(x,A)\,\mu(dx)
 =(\mu Q)(A).
\]
Introduce the joint probability laws
\[
 \mathsf M(dy,dz)=\mu'(dy)\widetilde Q(y,dz),\qquad
 \mathsf N(dy,dz)=\nu(dy)P(y,dz).
\]
Their second marginals are $\mu Q$ and $\nu P$, respectively.
By data processing under the projection onto the second coordinate
and then the chain rule for relative entropy,
\begin{align*}
 \KL(\mu Q\|\nu P)
 &\le\KL(\mathsf M\|\mathsf N)\\
 &=\KL(\mu'\|\nu)+
 \int_{\R^d}\KL(\widetilde Q(y,\cdot)\|P(y,\cdot))\,\mu'(dy).
\end{align*}
Convexity of relative entropy in the first argument gives
\begin{align*}
 \KL(\widetilde Q(y,\cdot)\|P(y,\cdot))
 &\le\int_{\R^d}\KL(Q(x,\cdot)\|P(y,\cdot))\,\pi_y(dx).
\end{align*}
Substituting this bound and using the disintegration of $\pi$
proves \eqref{eq:shifted-chain}. The inequalities are valid with
extended-real values; if the right-hand side is infinite the claim
is immediate.
\end{proof}

\subsection{Auxiliary interpolating laws}

Let $\xi\in\mathcal P_2(\R^d)$ be an arbitrary reference law
and write $\rho_n=\xi P^n$, while $\nu_n=\mu_0\widehat P^n$.
Choose deterministic shifts $\eta_0,\ldots,\eta_{N-1}\in[0,1]$
with $\eta_{N-1}=1$.

Start with $\xi_0=\xi$. Given $\xi_n$, take an optimal
quadratic Wasserstein coupling $(Y_n,Y'_n)$ of $(\nu_n,\xi_n)$
and denote
\begin{equation}\label{eq:shift-distance}
 d_n^2=W_2^2(\nu_n,\xi_n)=\E\norm{Y_n-Y'_n}^2.
\end{equation}
Define the shifted point
\begin{equation}\label{eq:aux-shift}
 \widetilde Y_n=(1-\eta_n)Y_n'+\eta_n Y_n,
 \qquad \widetilde\xi_n=\Law(\widetilde Y_n).
\end{equation}
The identities
\begin{equation}\label{eq:shift-identities}
 \widetilde Y_n-Y_n'=\eta_n(Y_n-Y_n'),\qquad
 Y_n-\widetilde Y_n=(1-\eta_n)(Y_n-Y_n')
\end{equation}
are used to control the entropy and transport costs, respectively.
All couplings exist since the measures have finite second moments;
they need not be simultaneously optimal couplings of whole paths.

Set
\[
 Q_n=\begin{cases}
 P,&0\le n\le N-2,\\
 \widehat P,&n=N-1,
 \end{cases}
 \qquad \xi_{n+1}=\widetilde\xi_nQ_n .
\]
In particular, $\xi_0=\rho_0=\xi$. Because $\eta_{N-1}=1$,
$\widetilde Y_{N-1}=Y_{N-1}$, so
\begin{equation}\label{eq:aux-terminal}
 \xi_N=\nu_{N-1}\widehat P=\nu_N .
\end{equation}
Thus the auxiliary law starts from the reference law and terminates
at the SGLD law, applying only the exact kernel at the intermediate
steps.

\begin{lemma}[Entropy telescoping]\label{lem:shifted-entropy}
For these auxiliary laws,
\begin{equation}\label{eq:entropy-telescope}
 \KL(\nu_N\|\xi P_T)
 \le\sum_{n=0}^{N-1}
 \E\KL(Q_n(\widetilde Y_n,\cdot)\|P(Y_n',\cdot)).
\end{equation}
Moreover, under \eqref{eq:regularity}--\eqref{eq:cross-regularity},
\begin{equation}\label{eq:shift-kl}
 \KL(\nu_N\|\xi P_T)
 \le c\sum_{n=0}^{N-2}\eta_n^2d_n^2+c'd_{N-1}^2+\bar b^2.
\end{equation}
\end{lemma}
\begin{proof}
Apply Lemma~\ref{lem:shifted-chain} to
$\mu=\widetilde\xi_n$, $\mu'=\xi_n$ and $\nu=\rho_n$ with
the kernels $Q_n,P$, using the particular coupling
$(\widetilde Y_n,Y_n')$. As $\rho_{n+1}=\rho_nP$, this gives
\[
 \KL(\xi_{n+1}\|\rho_{n+1})
 \le\KL(\xi_n\|\rho_n)
 +\E\KL(Q_n(\widetilde Y_n,\cdot)\|P(Y_n',\cdot)).
\]
Iterating, using $\KL(\xi_0\|\rho_0)=0$ and
\eqref{eq:aux-terminal}, yields \eqref{eq:entropy-telescope}.
At each intermediate step, \eqref{eq:regularity} and
\eqref{eq:shift-identities} imply
\begin{align*}
 \E\KL(P(\widetilde Y_n,\cdot)\|P(Y_n',\cdot))
 &\le c\E\norm{\widetilde Y_n-Y_n'}^2
 =c\eta_n^2d_n^2 .
\end{align*}
At the final step $Q_{N-1}=\widehat P$ and
$\widetilde Y_{N-1}=Y_{N-1}$. Hence
\begin{align*}
 \E\KL(\widehat P(Y_{N-1},\cdot)\|P(Y'_{N-1},\cdot))
 &\le c'\E\norm{Y_{N-1}-Y'_{N-1}}^2
       +\E b_\lambda(Y_{N-1})^2\\
 &\le c'd_{N-1}^2+\bar b^2
\end{align*}
by \eqref{eq:shift-averages}. Combining the intermediate and
terminal estimates proves \eqref{eq:shift-kl}.
\end{proof}

\begin{lemma}[Shifted Wasserstein recursion]\label{lem:shifted-distance}
For $0\le n\le N-2$ the distances in \eqref{eq:shift-distance}
satisfy
\begin{equation}\label{eq:shift-rec}
 d_{n+1}^2
 \le K^2(1-\eta_n)^2d_n^2
       +2a_1(1-\eta_n)d_n+a_0^2.
\end{equation}
\end{lemma}
\begin{proof}
The marginal laws at step $n+1$ are
$\nu_n\widehat P$ and $\widetilde\xi_n P$ for $n\le N-2$.
Conditionally on the pair $(Y_n,\widetilde Y_n)$, couple the two
transition kernels optimally. A measurable selection of optimal
couplings is available for probability kernels with finite second
moments on $\R^d$. Integrating the conditional plans gives
\begin{align*}
 d_{n+1}^2
 &=W_2^2(\nu_n\widehat P,\widetilde\xi_n P)\\
 &\le\E W_2^2(\widehat P(Y_n,\cdot),P(\widetilde Y_n,\cdot)).
\end{align*}
By \eqref{eq:local-recursion} the last expression is at most
\[
 K^2\E\norm{Y_n-\widetilde Y_n}^2+
 2\E[A_1(Y_n)\norm{Y_n-\widetilde Y_n}]
 +\E A_0(Y_n)^2.
\]
Using \eqref{eq:shift-identities}, the first term equals
$K^2(1-\eta_n)^2d_n^2$. Cauchy--Schwarz, together with the fact
that $Y_n\sim\nu_n$, gives
\begin{align*}
 \E[A_1(Y_n)\norm{Y_n-\widetilde Y_n}]
 &=(1-\eta_n)\E[A_1(Y_n)\norm{Y_n-Y_n'}]\\
 &\le(1-\eta_n)\norm{A_1}_{L^2(\nu_n)}d_n
 \le(1-\eta_n)a_1d_n .
\end{align*}
Finally $\E A_0(Y_n)^2\le a_0^2$ by
\eqref{eq:shift-averages}. This proves \eqref{eq:shift-rec}.
\end{proof}

\subsection{Shift optimization}

The recursion \eqref{eq:shift-rec} and entropy bound
\eqref{eq:shift-kl} have precisely the form considered in
\cite[Lemmas~B.5--B.6]{klframework}. We therefore
invoke the shift-optimization lemma directly rather than reproduce
its proof. Since $1\le K\le2$, its range of parameters includes
both regimes considered here, and its parameter $\bar N$ equals $N$.
It follows that there is a choice of shifts, satisfying
$\eta_{N-1}=1$, such that
\begin{equation}\label{eq:shift-optimized}
\begin{aligned}
 \KL(\nu_N\|\xi P_T)
 &\le\bar b^2+C_0(c+c')\bigg[
 \Psi_N(K)d_0^2\\
 &\hspace{12mm}+\big((K-1)N+1+\log N\big)a_0^2
 +Na_1^2\bigg],
\end{aligned}
\end{equation}
where $C_0$ is a universal numerical constant and
\[
 \Psi_N(K)=
 \begin{cases}
 \dfrac{K^{-1}-1}{K^{-N}-1},&K>1,\\[2pt]
 1/N,&K=1 .
 \end{cases}
\]
Here $\Psi_N(1)$ is the continuous extension of the quotient, and
we have replaced a maximum by the larger sum. For $N=1$ the same
bound follows directly from \eqref{eq:shift-kl} after increasing
$C_0$ if necessary. This also explains the harmless addition of
$1$ to the logarithmic factor.

Recall $c+c'=3\beta(1+L\lambda)^2/(4\lambda)$ from
\eqref{eq:cc}. In what follows write $C_{\rm sh}\ge1$ for a
universal constant large enough that
$C_0(c+c')\le C_{\rm sh}\beta(1+L\lambda)^2/\lambda$.
The reference gives a universal constant, not the explicit
coefficients of a particular shift schedule.

\begin{proof}[Proof of Theorem~\ref{thm:main}]
Take $\xi=\mu_0$, so $d_0=0$, and $K=e^{L\lambda}$ with
$\gamma=K-1$. Substitute the constants for the chosen moment bound
from \eqref{eq:shift-averages} into \eqref{eq:shift-optimized}.
Since $T=N\lambda$, we obtain
\begin{align*}
 \KL(\nu_N\|\mu_0P_T)
 &\le\lambda^2 B_*^2+
 C_{\rm sh}\beta(1+L\lambda)^2\lambda^2
 \bigg[(\gamma N+1+\log N)S_*^2\\
 &\hspace{16mm}+T\left(W_*+
 \frac{\gamma S_*}{\sqrt\lambda}\right)^2\bigg]
 =\mathcal D_{\lambda,N}.
\end{align*}
Under \eqref{eq:scaling}, for any bound $M\ge d^2$,
\eqref{eq:moment-averages} gives $H_2,Z_2\le C\sqrt M$ and
$H_4,Z_4\le CM$. Thus \eqref{eq:averaged-local} gives
$S_*^2+W_*^2+B_*^2\le CM$. Since $\gamma\le2L\lambda$ for
$L\lambda\le\log 2$, substitution yields
\begin{equation}\label{eq:D-M}
 \mathcal D_{\lambda,N}\le CM\lambda^2(1+N\lambda+\log N).
\end{equation}
The constants are nondecreasing in $M$, so for $M=M_N$ we may insert the
right-hand side of \eqref{eq:MN-order}, with $C\ge1$. This proves
\eqref{eq:main-N}.

\end{proof}

\begin{proof}[Proof of Theorem~\ref{thm:cvx-main}]
Under convexity, take $K=1$ and $\gamma=L\lambda$.
Using $\Psi_N(1)=1/N$ and
$d_0=W_2(\mu_0,\xi)$, substitution of the constants $S_*,W_*,B_*$
into \eqref{eq:shift-optimized} gives the more general estimate
\begin{equation}\label{eq:cvx-reference}
 \KL(\nu_N\|\xi P_T)
 \le\mathcal D^{\rm cvx}_{\lambda,N}
 +\frac{C_{\rm sh}\beta(1+L\lambda)^2}{T}
 W_2^2(\mu_0,\xi).
\end{equation}
Choosing $\xi=\mu_0$ eliminates the initial-distance term and
proves \eqref{eq:cvx-main}. The bounds on $S_*,W_*,B_*$ from the proof of
Theorem~\ref{thm:main} show that \eqref{eq:D-M} also holds for
$\mathcal D^{\rm cvx}_{\lambda,N}$. The case $M=M_N$ follows as before.

\end{proof}

\section{Proofs of the sampling and excess-risk bounds}
\label{sec:applications}

\paragraph{Normalizability and minimizers.}

For a finite convex $u$ with a normalizable Gibbs measure, each
sublevel set with nonempty interior is bounded. Indeed, an
unbounded convex set with interior has infinite volume, and the
Gibbs density is bounded below on a sublevel set. Continuity
then gives a minimizer $x_*$. Pick $R_*>0$ such that
$u(x)-u(x_*)\ge1$ on the sphere of radius $R_*$ about $x_*$.
Convexity along rays gives
$u(x)-u(x_*)\ge\norm{x-x_*}/R_*$ outside that sphere.
Thus the convex Gibbs law has all polynomial moments. Whenever normalizable, the Gibbs law is invariant and reversible for
$\beta^{-1}\Delta-\nabla u\cdot\nabla$.

\paragraph{Entropy comparison.}
For probability laws $\nu,\mu,\pi$ with the divergences finite,
the entropy variational inequality applied to
$\log(d\mu/d\pi)$ gives
\begin{equation}\label{eq:entropy-comparison}
 \KL(\nu\|\pi)\le2\KL(\nu\|\mu)+R_2(\mu\|\pi).
\end{equation}
Indeed, writing $f=d\mu/d\pi$,
$\int \log f\,d\nu\le \KL(\nu\|\mu)+\log\int f\,d\mu$.
The inequality extends by truncation, with the usual convention
for infinite divergences.

\begin{lemma}[Conditional comparison under LSI]\label{lem:conditional}
Suppose A1--A4 hold and the Gibbs law exists and
satisfies the LSI of Theorem~\ref{thm:lsi}. Write
$\nu_n^x=\delta_x\widehat P^n$. For $0<s\le T$,
\begin{equation}\label{eq:conditional}
 \KL(\nu_N\|\pi_\beta)
 \le 2\int\KL(\nu_N^x\|\delta_xP_T)\,\mu_0(dx)
       +J_s e^{-2\rho(T-s)/\beta}.
\end{equation}
\end{lemma}
\begin{proof}
First, $m_2(\pi_\beta)<\infty$. Indeed, linearizing LSI at constants
gives the Poincaré inequality with constant $\rho$. Apply it to
$g_R(x)=\min\{\norm{x},R\}$ by smooth approximation. The variance
is at most $1/\rho$. Choose $r$ with $\pi_\beta(B(0,r))\ge1/2$.
On this ball $g_R\le r$, so its mean is at most $r+\sqrt{2/\rho}$.
The second moments are thus uniformly bounded, and monotone
convergence proves the claim.

Apply the power-Harnack inequality \eqref{eq:power-harnack} at time $s$.
Multiply by $e^{-c_s\norm{x-y}^2}$ and integrate in $y$ against
$\pi_\beta$. Invariance, $L^2$ duality and Jensen's inequality give
\[
 R_2(\delta_xP_s\|\pi_\beta)
 \le-\log\int e^{-c_s\norm{x-y}^2}\,\pi_\beta(dy)
 \le 2c_s(\norm{x}^2+m_2(\pi_\beta)).
\]
For $g=d(\delta_xP_s)/d\pi_\beta$ and $a=e^{-2\rho(T-s)/\beta}$,
reversibility and LSI hypercontractivity yield
\[
 R_2(\delta_xP_T\|\pi_\beta)
 =2\log\norm{P_{T-s}g}_{L^2(\pi_\beta)}
 \le 2\log\norm{g}_{L^{1+a}(\pi_\beta)}
 \le \frac{2a}{1+a}R_2(\delta_xP_s\|\pi_\beta),
\]
where the last step interpolates between $L^1$ and $L^2$.
Apply \eqref{eq:entropy-comparison} to $\nu_N^x,\delta_xP_T,\pi_\beta$
and integrate in $x$. Convexity of KL in its first argument gives
\eqref{eq:conditional}. This argument never requires
$R_2(\mu_0P_s\|\pi_\beta)$ to be finite.
\end{proof}

\begin{proof}[Proof of Theorem~\ref{thm:lsi}]
The Gibbs density is bounded because smoothness gives
$u(x+z)\le u(x)+\ip{h(x)}{z}+L\norm z^2/2$.
Integrating the resulting Gaussian lower bound on the unnormalized
density shows that
$\int e^{-\beta u(y)}\,dy\ge e^{-\beta u(x)}(2\pi/(\beta L))^{d/2}$
for every $x$. Thus $\inf u>-\infty$, as required in \eqref{eq:energy}.

To estimate the integral in \eqref{eq:conditional}, use the shifted
construction conditionally on $Y_0=x$, starting both chains at $x$
and taking the same deterministic shifts for all $x$. At each step
choose the optimal plans measurably in $x$, as in the proof of
Lemma~\ref{lem:shifted-distance}. Denote the conditional distances
by $d_n(x)$ and set $\bar d_n^2=\int d_n(x)^2\,\mu_0(dx)$.
Before bounding the local terms uniformly, integrate the recursion
over $x$. Since $\int\nu_n^x\,\mu_0(dx)=\nu_n$, Cauchy--Schwarz gives
\[
 \int d_n(x)\norm{A_1}_{L^2(\nu_n^x)}\,\mu_0(dx)
 \le\bar d_n\norm{A_1}_{L^2(\nu_n)}\le\bar d_n a_1.
\]
The squared local terms for $A_0$ and $b_\lambda$ likewise average
to their unconditional squared norms. Thus \eqref{eq:shift-rec}
holds for $\bar d_n$ with $\bar d_0=0$, and \eqref{eq:shift-kl}
holds with the integrated conditional KL on the left and $\bar d_n$
on the right. Optimizing these common shifts as in
Theorem~\ref{thm:main} yields
\[
 \int\KL(\nu_N^x\|\delta_xP_T)\,\mu_0(dx)
 \le\mathcal D_{\lambda,N}.
\]
Lemma~\ref{lem:conditional} now gives \eqref{eq:lsi-sampling}.

For both this theorem and the LSI case of Corollary~\ref{cor:lip}, take $s=1$. Then, $J_1=O(d)$. Inserting \eqref{eq:main-N} in
\eqref{eq:lsi-sampling} proves \eqref{eq:lsi-N}, and the bound
$B_*^2\le Cd^2(1+N\lambda)^4\Lambda_N$ proves \eqref{eq:lsi-lip-N}. Choose $T_*=K\ell_d$ for sufficiently large
$K\ge1$, put $N=\lceil T_*/\lambda\rceil$, and take
\[
 \lambda=\begin{cases}
 c\varepsilon/(d^2\ell_d^5),&\text{without A7},\\
 c\sqrt\varepsilon/(d\ell_d^{5/2}),&\text{with A7}.
 \end{cases}
\]
For sufficiently small fixed $c>0$, both choices meet the step
restriction \eqref{eq:cvx-step}.
Then $T=N\lambda=O(\ell_d)$, $\lambda(1+T)T=O(1)$ and
$\log N=O(\ell_d+|\log c|)$. The mixing term is at most
$\varepsilon/2$. In \eqref{eq:energy}, $b_0=O(d)$ and $g_d=O(d)$,
so $M=O(d^2\ell_d^4)$. Hence $S^2+B^2=O(d^2\ell_d^4)$ and under
A7, $W=O(d\ell_d^2)$. Without A7, the discretization term in
Corollary~\ref{cor:lip} is $O(c\varepsilon)$. With A7, the term
$2\mathcal D_{\lambda,N}$ in \eqref{eq:lsi-sampling} is
$O(c^2(1+|\log c|)\varepsilon)$. Decreasing $c$ makes either
term at most $\varepsilon/2$.

\end{proof}

\paragraph{Convex horizon estimate.}
For a normalizable convex Gibbs law, we sharpen the moment estimate
by comparing with a stationary diffusion. This controls the quadratic
term in \eqref{eq:Wx} even for growing $T$.

Let $\bar X_0\sim\pi_\beta$ be independent of $Y_0$ and the driving
noises. Drive $\bar X$ by Brownian increments
$\sqrt\lambda G_{k+1}$ on the grid, using independent Brownian bridges.
Write $X_k'=\bar X_{k\lambda}$, $D_k=Y_k-X_k'$ and $F=I-\lambda h$.
Let $\mathcal F_k$ contain the initial states and the Brownian and
oracle history through step $k$. Then
\[
 D_{k+1}=F(Y_k)-F(X_k')-\lambda Z(Y_k,\omega_{k+1})+R_k,\qquad
 R_k=\int_0^\lambda [h(\bar X_{k\lambda+s})-h(X_k')]\,ds .
\]
Below $c$ denotes a finite constant independent of $k,\lambda,T$,
which may change between displays. Stationarity and the polynomial
moments of $\pi_\beta$ imply
\[
 \lp{R_k}4\le L\int_0^\lambda
 \left(s\lp{h(X_k')}4+\sqrt{2s/\beta}\,[d(d+2)]^{1/4}\right)ds
 \le c\lambda^{3/2}.
\]
By the weak-error proof,
$r_k=\E[R_k\mid\mathcal F_k]$ satisfies
$\norm{r_k}\le\lambda^2W(X_k')$, hence $\lp{r_k}4\le c\lambda^2$.
Here the eighth moment used to bound $\lp{W(X_k')}4$ belongs to the
stationary law alone.

Put $A_k=F(Y_k)-F(X_k')+r_k$, $B_k=D_{k+1}-A_k$ and
$p_k=\lp{D_k}4$. Nonexpansiveness of $F$, the oracle moment bound
and $\lp{Y_k}4\le p_k+\lp{X_k'}4$ give
\[
 \lp{A_k}{4}\le p_k+c\lambda^2,\qquad
 \lp{B_k}{4}\le c\lambda(1+p_k),\qquad
 \E[B_k\mid\mathcal F_k]=0 .
\]
Expand $\norm{A_k+B_k}^4$. The linear term in $B_k$ vanishes
in expectation. H\"older's inequality bounds the remaining terms by
\begin{align*}
 p_{k+1}^4
 &\le \lp{A_k}{4}^4+6\lp{A_k}{4}^2\lp{B_k}{4}^2
       +4\lp{A_k}{4}\lp{B_k}{4}^3+\lp{B_k}{4}^4\\
 &\le p_k^4+c\lambda^2(1+p_k^4).
\end{align*}
Thus $1+p_k^4\le e^{c\lambda T}(1+p_0^4)$ for $k\le N$.
When $\lambda T\le1$, we can therefore take $M=O(1)$ in
\eqref{eq:moment-averages} for the convex sampling bounds.
Using these constants in \eqref{eq:averaged-local} gives
$S_*,W_*,B_*=O(1)$ and hence
\begin{equation}\label{eq:cvx-horizon}
 \mathcal D^{\rm cvx}_{\lambda,N}
 =O\bigl(\lambda^2(1+T+\log N)\bigr)
 \qquad\text{when }\lambda T\le1.
\end{equation}

Suppose $\int\norm{x}^4\,\pi_\beta(dx)=O(d^2)$.
We detail the moment estimate because constants in a fixed-dimensional
stationary coupling may depend on $d$. In the coupling above for
\eqref{eq:cvx-horizon}, put $z_k=\|D_k\|_{L^4}/\sqrt d$.
The stationary increment estimate gives
$\|R_k\|_{L^4}=O(\sqrt d\,\lambda^{3/2})$. Under A7 the conditional
mean satisfies $\|r_k\|_{L^4}=O(d\lambda^2)$, since the eighth
moment of the log-concave target is $O(d^4)$ by moment comparison
(applied to the Euclidean norm). Indeed, for $a=4\int\norm{x}\,d\pi_\beta$,
the ball of radius $a$ has mass at least $3/4$. For $t>1$, mixing
the exterior of the ball of radius $ta$ with the ball of radius $a$
with respective weights $2/(t+1)$ and $(t-1)/(t+1)$ gives points
outside the ball of radius $a$. Log-concavity thus bounds the tail
by $\tfrac14 3^{-(t-1)/2}$. Integration gives the claimed moment.

Divide $A_k,B_k$ in that proof by $\sqrt d$. Their $L^4$ norms
are bounded by $z_k+O(\delta)$ and $O(\lambda(1+z_k))$, respectively,
where $\delta=\sqrt d\lambda^2$ under A7 and
$\delta=\lambda^{3/2}$ otherwise. The centred fourth-power expansion
therefore gives, for $\delta\le1$,
\[
 1+z_{k+1}^4\le(1+c(\delta+\lambda^2))(1+z_k^4)
\]
with dimension-independent $c$. Since $z_0=O(1)$ and
$\lambda^2\le\delta$, iteration gives, for $\delta\le1$,
\begin{equation}\label{eq:cvx-MN}
 \max_{k\le N}\E\norm{Y_k}^4\le Cd^2e^{c\delta N},\qquad
 \delta=\begin{cases}
 \sqrt d\,\lambda^2,&\text{with A7},\\
 \lambda^{3/2},&\text{without A7}.
 \end{cases}
\end{equation}
Hence $M=O(d^2)$ provided
$\sqrt d\,\lambda T=O(1)$ with A7 or $T\sqrt\lambda=O(1)$ without A7.

\begin{proof}[Proof of Theorem~\ref{thm:cvx-sampling}]
In \eqref{eq:cvx-reference}, take $\xi=\pi_\beta$ and use invariance.
The initial $W_2$ distance is finite by A4 and the Gibbs moment bound.

Under the stated moment conditions $W_2^2(\mu_0,\pi_\beta)=O(d)$.
Inserting \eqref{eq:cvx-MN} in \eqref{eq:D-M} for
$\mathcal D^{\rm cvx}_{\lambda,N}$ proves \eqref{eq:cvx-N}. For the
iteration count, take $T_*=K d/\varepsilon$, $\lambda=c\varepsilon^{3/2}/d^{3/2}$
and $N=\lceil T_*/\lambda\rceil$. For large fixed $K$ the initial
term is at most $\varepsilon/2$. Since $\sqrt d\,\lambda T=O(1)$,
the coupling above gives $M=O(d^2)$. The bound \eqref{eq:D-M}
and $\log N=O(T+|\log c|)$ bound the remaining term by
$O(c^2(1+|\log c|)\varepsilon)$. Choose $c$ sufficiently small.

\end{proof}

\begin{proof}[Proof of Corollary~\ref{cor:cvx-warm}]
For $f=d\mu_0/d\pi_\beta$, the variance decay of the reversible
semigroup under the Poincaré inequality gives
\[
 \Var_{\pi_\beta}(P_tf)
 \le e^{-2\kappa t/\beta}\Var_{\pi_\beta}(f).
\]
This follows by differentiating the variance and applying the
Poincaré inequality to the Dirichlet form
$\beta^{-1}\int\norm{\nabla P_tf}^2\,d\pi_\beta$. Since
$R_2(\mu_0P_t\|\pi_\beta)=\log(1+\Var_{\pi_\beta}(P_tf))$,
\eqref{eq:entropy-comparison} implies \eqref{eq:cvx-warm}.
Inserting \eqref{eq:cvx-MN} in \eqref{eq:D-M} for
$\mathcal D^{\rm cvx}_{\lambda,N}$ and using $\log(1+x)\le x$ proves
\eqref{eq:warm-N}. For the iteration count, take
\[
 t_*=\frac{\beta}{2\kappa}
      \log\left(1+\frac{2(e^{R_2^0}-1)}{\varepsilon}\right),
 \qquad N=\max\{1,\lceil t_*/\lambda\rceil\}.
\]
The logarithm term in \eqref{eq:cvx-warm} is then at most
$\varepsilon/2$. Here $t_*=O(\ell_d)$. Choose
$\lambda=c\sqrt\varepsilon/(d\sqrt{\ell_d})$.
Then $\sqrt d\,\lambda T=O(\sqrt{\varepsilon\ell_d/d})=O(1)$,
so the stationary coupling gives $M=O(d^2)$. By
\eqref{eq:D-M} and $\log N=O(\ell_d+|\log c|)$,
the remaining term is at most $\varepsilon/2$ for small enough $c$.

\end{proof}

\begin{proof}[Proof of Corollary~\ref{cor:lip}]
Under LSI, apply the first inequality of \eqref{eq:lip} with
initial point $x$ and integrate in $x$. The sum of local costs
averages to $\sum_{k<N}\E b_\lambda(Y_k)^2\le\lambda T B_*^2$.
Lemma~\ref{lem:conditional} gives the stated result without A7.
For the convex warm start, combine \eqref{eq:lip} and
\eqref{eq:entropy-comparison} with the Poincaré variance decay
in the proof of Corollary~\ref{cor:cvx-warm}. For the
arbitrary convex start, apply \eqref{eq:lip-ref} with
$\xi=\pi_\beta$ and use invariance.

The LSI iteration count was derived in the proof of Theorem~\ref{thm:lsi}.
In the convex case without A7, conditional Jensen gives
$\|r_k\|_{L^4}\le\|R_k\|_{L^4}=O(\sqrt d\,\lambda^{3/2})$.
The normalized coupling estimate above therefore gives $M=O(d^2)$
and $B_*^2=O(d^2)$ whenever $T\sqrt\lambda=O(1)$. In general,
\eqref{eq:cvx-MN} gives $B_*^2\le Cd^2e^{c\lambda^{3/2}N}$, which
proves \eqref{eq:cvx-lip-N} and \eqref{eq:warm-lip-N}.
For a general start use $T_*=Kd/\varepsilon$ and
$\lambda=c\varepsilon^2/d^3$. For a warm start take
$T_*=K\ell_d$ and $\lambda=c\varepsilon/(d^2\ell_d)$.
In each case $N=\lceil T_*/\lambda\rceil$ gives $T\sqrt\lambda=O(1)$
and $\lambda T B_*^2=O(c\varepsilon)$. Choosing $K$ large and then
$c$ small makes the total error at most $\varepsilon$.

\end{proof}

\begin{proof}[Proof of Theorem~\ref{thm:cvx-risk}]
Let $U=u-u^*$ and choose a minimizer $x_*$. Convexity gives
$U(x_*+(1-s)(x-x_*))\le (1-s)U(x)$. A change of variables yields
\[
 \int e^{-(1-s)\beta U(x)}\,dx
 \le (1-s)^{-d}\int e^{-\beta U(x)}\,dx.
\]
Thus $\log\E_{\pi_\beta}e^{s\beta U}\le d\log(1/(1-s))$.
The entropy variational inequality applied to $s\beta U$ gives the result.
\end{proof}

\begin{proof}[Proof of Theorem~\ref{thm:diss-risk}]
Integrating \eqref{eq:diss-risk} along a ray gives, for $r\ge1$
and $\norm\theta=1$,
\[
 u(r\theta)\ge u(\theta)+\tfrac m2(r^2-1)-b\log r.
\]
Since $u$ is continuous on the unit sphere, it is coercive and
attains its minimum at some $x_*$. Put $U=u-u^*$ and
$Z(a)=\int_{\R^d}e^{-aU(x)}\,dx$. The lower bound gives Gaussian
tails for every $a>0$. Integrating the divergence of $xe^{-aU(x)}$
over expanding balls therefore yields
\[
 m\,m_2(\pi_a)-b\le \int\ip{x}{h(x)}\,\pi_a(dx)=d/a.
\]
Set $v_a=(b+d/a)/(md)$ and let $G_a=\mathcal N(0,v_a I_d)$.
Nonnegativity of $\KL(\pi_a\|G_a)$ and $U\ge0$ give
\begin{align*}
 \log Z(a)
 &\le \tfrac d2\log(2\pi v_a)+\frac{m_2(\pi_a)}{2v_a}
       -a\E_{\pi_a}U
 \le \tfrac d2\log(2\pi e v_a).
\end{align*}
Conversely, A1 and $h(x_*)=0$ imply
$U(x)\le L\norm{x-x_*}^2/2$, so $Z(\beta)\ge(2\pi/(\beta L))^{d/2}$.
Taking $a=\beta/2$ in the upper bound yields
\[
 \log\E_{\pi_\beta}e^{\beta U/2}
 =\log\frac{Z(\beta/2)}{Z(\beta)}
 \le \frac d2\log\left[\frac{eL}{m}
                   \left(2+\frac{\beta b}{d}\right)\right].
\]
The entropy variational inequality applied to $\beta U/2$ gives
\eqref{eq:risk-d}. Substitution of the LSI bounds from
Corollary~\ref{cor:lip} and Theorem~\ref{thm:lsi} proves the two
finite-time estimates.
\end{proof}

\section{Use of AI}

I certify that the ideas of this paper are my own. LLMs have been
used to improve the organization and proof presentation and to assist
with the weak-error and convex moment estimates, part of the KL proof between the SGLD and Euler scheme, and using hypercontractivity to remove the need of a warm start in LSI sampling results. LLM assistance was also used in improving the introduction and literature comparison.


\begin{thebibliography}{99}

\bibitem{klframework}
J.~M.~Altschuler and S.~Chewi,
\emph{Shifted Composition III: Local Error Framework for KL Divergence},
Foundations of Computational Mathematics, 2026.
\url{https://doi.org/10.1007/s10208-026-09753-x}.
Preprint with the appendix numbering used here:
\url{https://arxiv.org/abs/2412.17997v1}.

\bibitem{Bobkov1999}
S.~G.~Bobkov,
\emph{Isoperimetric and analytic inequalities for log-concave
probability measures},
Annals of Probability \textbf{27}(4), pp.~1903--1921, 1999.

\bibitem{Dalalyan2017}
A.~S.~Dalalyan,
\emph{Theoretical guarantees for approximate sampling from smooth and
log-concave densities},
Journal of the Royal Statistical Society, Series B \textbf{79}(3),
651--676, 2017. \url{https://arxiv.org/abs/1412.7392}.

\bibitem{DurmusMoulines2017}
A.~Durmus and E.~Moulines,
\emph{Nonasymptotic convergence analysis for the unadjusted Langevin algorithm},
Annals of Applied Probability \textbf{27}(3), 1551--1587, 2017.
\url{https://arxiv.org/abs/1507.05021}.

\bibitem{DurmusMoulines2019}
A.~Durmus and E.~Moulines,
\emph{High-dimensional Bayesian inference via the unadjusted Langevin algorithm},
Bernoulli \textbf{25}(4A), 2854--2882, 2019.
\url{https://arxiv.org/abs/1605.01559}.

\bibitem{Majka2018}
M.~B.~Majka, A.~Mijatovi\'c and L.~Szpruch,
\emph{Non-asymptotic bounds for sampling algorithms without log-concavity},
arXiv:1808.07105, 2018. \url{https://arxiv.org/abs/1808.07105}.

\bibitem{Vempala2019}
S.~S.~Vempala and A.~Wibisono,
\emph{Rapid convergence of the unadjusted Langevin algorithm:
Isoperimetry suffices}, Advances in Neural Information Processing Systems
\textbf{32}, 2019. \url{https://arxiv.org/abs/1903.08568}.

\bibitem{Erdogdu2021}
M.~A.~Erdogdu and R.~Hosseinzadeh,
\emph{On the convergence of Langevin Monte Carlo: The interplay between
tail growth and smoothness}, Proceedings of Machine Learning Research
\textbf{134}, 1776--1822, 2021.
\url{https://proceedings.mlr.press/v134/erdogdu21a.html}.

\bibitem{Erdogdu2022}
M.~A.~Erdogdu, R.~Hosseinzadeh and S.~Zhang,
\emph{Convergence of Langevin Monte Carlo in chi-squared and R\'enyi divergence},
Proceedings of Machine Learning Research \textbf{151}, 8151--8175, 2022.
\url{https://proceedings.mlr.press/v151/erdogdu22a.html}.

\bibitem{Chewi2022}
S.~Chewi, M.~A.~Erdogdu, M.~B.~Li, R.~Shen and M.~Zhang,
\emph{Analysis of Langevin Monte Carlo from Poincar\'e to log-Sobolev},
Conference on Learning Theory, 2022.
\url{https://arxiv.org/abs/2112.12662}.

\bibitem{Mousavi2023}
A.~Mousavi-Hosseini, T.~K.~Farghly, Y.~He, K.~Balasubramanian and
M.~A.~Erdogdu,
\emph{Towards a complete analysis of Langevin Monte Carlo:
Beyond Poincar\'e inequality}, Proceedings of Machine Learning Research
\textbf{195}, 2023.
\url{https://proceedings.mlr.press/v195/mousavi-hosseini23a.html}.

\bibitem{DalalyanKaragulyan2019}
A.~S.~Dalalyan and A.~Karagulyan,
\emph{User-friendly guarantees for the Langevin Monte Carlo with
inaccurate gradient},
Stochastic Processes and their Applications \textbf{129},
pp.~5278--5311, 2019.
\url{https://doi.org/10.1016/j.spa.2019.02.016}.

\bibitem{DasNagarajRaj2023}
A.~Das, D.~M.~Nagaraj, and A.~Raj,
\emph{Utilising the CLT structure in stochastic gradient based sampling:
Improved analysis and faster algorithms},
Proceedings of Machine Learning Research \textbf{195},
pp.~4072--4129, 2023.
\url{https://proceedings.mlr.press/v195/das23b.html}.

\bibitem{LiWang2025}
L.~Li and Y.~Wang,
\emph{A sharp uniform-in-time error estimate for stochastic gradient
Langevin dynamics},
CSIAM Transactions on Applied Mathematics \textbf{6}(4),
pp.~711--759, 2025.
\url{https://doi.org/10.4208/csiam-am.SO-2024-0039}.

\bibitem{LytrasNtousis2026}
I.~Lytras and A.~Ntousis,
\emph{Error estimates for tamed Euler and randomized Euler schemes
for SDEs with locally Lipschitz drift with applications to
non-logconcave sampling and optimization},
arXiv:2605.24937, 2026.
\url{https://arxiv.org/abs/2605.24937}.

\bibitem{MouEtAl2022}
W.~Mou, N.~Flammarion, M.~J.~Wainwright, and P.~L.~Bartlett,
\emph{Improved bounds for discretization of Langevin diffusions:
Near-optimal rates without convexity},
Bernoulli \textbf{28}(3), pp.~1577--1601, 2022.
\url{https://arxiv.org/abs/1907.11331}.

\bibitem{PaulinWhalleyConvolution2026}
D.~Paulin and P.~A.~Whalley,
\emph{Theoretical guarantees for stochastic gradient sampling methods
via Gaussian convolution inequalities},
arXiv:2604.24632v3, 2026.
\url{https://arxiv.org/abs/2604.24632}.

\bibitem{PaulinWhalley2026}
D.~Paulin and P.~A.~Whalley,
\emph{Theoretical guarantees for stochastic gradient Langevin dynamics},
arXiv:2610.01651, 2026.
\url{https://arxiv.org/abs/2610.01651}.

\bibitem{Raginsky2017}
M.~Raginsky, A.~Rakhlin, and M.~Telgarsky,
\emph{Non-convex learning via stochastic gradient Langevin dynamics:
A nonasymptotic analysis},
Proceedings of Machine Learning Research \textbf{65},
pp.~1674--1703, 2017.
\url{https://proceedings.mlr.press/v65/raginsky17a.html}.

\bibitem{WellingTeh2011}
M.~Welling and Y.~W.~Teh,
\emph{Bayesian learning via stochastic gradient Langevin dynamics},
Proceedings of the 28th International Conference on Machine Learning,
pp.~681--688, 2011.
\url{https://icml.cc/2011/papers/398_icmlpaper.pdf}.

\bibitem{ZhangAkyildizDamoulasSabanis2023}
Y.~Zhang, \"O.~D.~Akyildiz, T.~Damoulas, and S.~Sabanis,
\emph{Nonasymptotic estimates for stochastic gradient Langevin dynamics
under local conditions in nonconvex optimization},
Applied Mathematics \& Optimization, 2023.
\url{https://doi.org/10.1007/s00245-022-09932-6}.

\bibitem{SabanisZhang2020}
S.~Sabanis and Y.~Zhang,
\emph{A fully data-driven approach to minimizing CVaR for portfolio of
assets via SGLD with discontinuous updating},
arXiv:2007.01672, 2020.
\url{https://arxiv.org/abs/2007.01672}.

\bibitem{LimNeufeldSabanisZhang2025}
D.-Y.~Lim, A.~Neufeld, S.~Sabanis and Y.~Zhang,
\emph{Langevin dynamics based algorithm e-TH$\varepsilon$O POULA for
stochastic optimization problems with discontinuous stochastic gradient},
Mathematics of Operations Research \textbf{50}(3), 2333--2374, 2025.
\url{https://doi.org/10.1287/moor.2022.0307}.

\bibitem{DingSabanisZhang2026}
Y.~Ding, S.~Sabanis and Y.~Zhang,
\emph{Non-asymptotic analysis of SGLD with discontinuous stochastic
gradients: a new route to portfolio CVaR minimization},
arXiv:2611.00578, 2026.
\url{https://arxiv.org/abs/2611.00578}.

\bibitem{GuoShamaiVerdu2005}
D.~Guo, S.~Shamai and S.~Verd\'u,
\emph{Mutual information and minimum mean-square error in Gaussian channels},
IEEE Transactions on Information Theory \textbf{51}(4),
pp.~1261--1282, 2005.
\url{https://doi.org/10.1109/TIT.2005.844072}.

\bibitem{PolyanskiyWu2025}
Y.~Polyanskiy and Y.~Wu,
\emph{Information Theory: From Coding to Learning},
Cambridge University Press, 2025.

\bibitem{Talagrand1996}
M.~Talagrand,
\emph{Transportation cost for Gaussian and other product measures},
Geometric and Functional Analysis \textbf{6},
pp.~587--600, 1996.

\bibitem{TehThieryVollmer2016}
Y.~W.~Teh, A.~H.~Thiery and S.~J.~Vollmer,
\emph{Consistency and fluctuations for stochastic gradient Langevin dynamics},
Journal of Machine Learning Research \textbf{17}, 2016.
\url{https://arxiv.org/abs/1409.0578}.

\bibitem{VollmerZygalakisTeh2016}
S.~J.~Vollmer, K.~C.~Zygalakis and Y.~W.~Teh,
\emph{Exploration of the (non-)asymptotic bias and variance of stochastic gradient Langevin dynamics},
Journal of Machine Learning Research \textbf{17}, 2016.
\url{https://arxiv.org/abs/1501.00438}.

\bibitem{BrosseDurmusMoulines2018}
N.~Brosse, A.~Durmus and \'E.~Moulines,
\emph{The promises and pitfalls of stochastic gradient Langevin dynamics},
Advances in Neural Information Processing Systems \textbf{31}, 2018.
\url{https://arxiv.org/abs/1811.10072}.

\bibitem{BakerFearnheadFoxNemeth2019}
J.~Baker, P.~Fearnhead, E.~B.~Fox and C.~Nemeth,
\emph{Control variates for stochastic gradient MCMC},
Statistics and Computing \textbf{29}(3), 599--615, 2019.
\url{https://doi.org/10.1007/s11222-018-9826-2}.

\bibitem{ChatterjiEtAl2018}
N.~S.~Chatterji, N.~Flammarion, Y.-A.~Ma, P.~L.~Bartlett and M.~I.~Jordan,
\emph{On the theory of variance reduction for stochastic gradient Monte Carlo},
International Conference on Machine Learning, 2018.
\url{https://arxiv.org/abs/1802.05431}.

\bibitem{NemethFearnhead2021}
C.~Nemeth and P.~Fearnhead,
\emph{Stochastic gradient Markov chain Monte Carlo},
Journal of the American Statistical Association \textbf{116}(533), 433--450, 2021.
\url{https://doi.org/10.1080/01621459.2020.1847120}.

\bibitem{BarkhagenEtAl2021}
M.~Barkhagen, N.~H.~Chau, \'E.~Moulines, M.~R\'asonyi, S.~Sabanis and Y.~Zhang,
\emph{On stochastic gradient Langevin dynamics with dependent data streams in the logconcave case},
Bernoulli \textbf{27}(1), 1--33, 2021.
\url{https://doi.org/10.3150/19-BEJ1187}.

\bibitem{DurmusMajewskiMiasojedow2019}
A.~Durmus, S.~Majewski and B.~Miasojedow,
\emph{Analysis of Langevin Monte Carlo via convex optimization},
Journal of Machine Learning Research \textbf{20}, 2019.
\url{https://arxiv.org/abs/1802.09188}.

\bibitem{XuChenZouGu2018}
P.~Xu, J.~Chen, D.~Zou and Q.~Gu,
\emph{Global convergence of Langevin dynamics based algorithms for nonconvex optimization},
Advances in Neural Information Processing Systems \textbf{31}, 2018.
\url{https://arxiv.org/abs/1707.06618}.

\bibitem{ZouXuGu2021}
D.~Zou, P.~Xu and Q.~Gu,
\emph{Faster convergence of stochastic gradient Langevin dynamics for non-log-concave sampling},
Conference on Uncertainty in Artificial Intelligence, 2021.
\url{https://arxiv.org/abs/2010.09597}.

\bibitem{ChauEtAl2021}
N.~H.~Chau, \'E.~Moulines, M.~R\'asonyi, S.~Sabanis and Y.~Zhang,
\emph{On stochastic gradient Langevin dynamics with dependent data streams: The fully nonconvex case},
SIAM Journal on Mathematics of Data Science \textbf{3}(3), 959--986, 2021.
\url{https://doi.org/10.1137/20M1355392}.

\bibitem{KinoshitaSuzuki2022}
Y.~Kinoshita and T.~Suzuki,
\emph{Improved convergence rate of stochastic gradient Langevin dynamics with variance reduction and its application to optimization},
Advances in Neural Information Processing Systems \textbf{35}, 2022.
\url{https://arxiv.org/abs/2203.16217}.

\bibitem{HutzenthalerJentzenKloeden2011}
M.~Hutzenthaler, A.~Jentzen and P.~E.~Kloeden,
\emph{Strong and weak divergence in finite time of Euler's method for stochastic differential equations with non-globally Lipschitz continuous coefficients},
Proceedings of the Royal Society A \textbf{467}(2130), 1563--1576, 2011.
\url{https://doi.org/10.1098/rspa.2010.0348}.

\bibitem{HutzenthalerJentzenKloeden2012}
M.~Hutzenthaler, A.~Jentzen and P.~E.~Kloeden,
\emph{Strong convergence of an explicit numerical method for SDEs with nonglobally Lipschitz continuous coefficients},
Annals of Applied Probability \textbf{22}(4), 1611--1641, 2012.
\url{https://doi.org/10.1214/11-AAP803}.

\bibitem{Sabanis2013}
S.~Sabanis,
\emph{A note on tamed Euler approximations},
Electronic Communications in Probability \textbf{18}, no.~47, 1--10, 2013.
\url{https://doi.org/10.1214/ECP.v18-2824}.

\bibitem{BrosseDurmusMoulinesSabanis2019}
N.~Brosse, A.~Durmus, \'E.~Moulines and S.~Sabanis,
\emph{The tamed unadjusted Langevin algorithm},
Stochastic Processes and their Applications \textbf{129}(10), 3638--3663, 2019.
\url{https://doi.org/10.1016/j.spa.2018.10.002}.

\bibitem{LytrasSabanis2025}
I.~Lytras and S.~Sabanis,
\emph{Taming under isoperimetry},
Stochastic Processes and their Applications \textbf{188}, 104684, 2025.
\url{https://doi.org/10.1016/j.spa.2025.104684}.

\bibitem{LytrasMertikopoulos2024}
I.~Lytras and P.~Mertikopoulos,
\emph{Tamed Langevin sampling under weaker conditions},
arXiv:2405.17693, 2024.
\url{https://arxiv.org/abs/2405.17693}.

\bibitem{LytrasSabanisZhang2025}
I.~Lytras, S.~Sabanis and Y.~Zhang,
\emph{kTULA: A Langevin sampling algorithm with improved KL bounds under super-linear log-gradients},
arXiv:2506.04878, 2025.
\url{https://arxiv.org/abs/2506.04878}.

\bibitem{LovasEtAl2023}
A.~Lovas, I.~Lytras, M.~R\'asonyi and S.~Sabanis,
\emph{Taming neural networks with TUSLA: Nonconvex learning via adaptive stochastic gradient Langevin algorithms},
SIAM Journal on Mathematics of Data Science \textbf{5}(2), 323--345, 2023.
\url{https://doi.org/10.1137/22M1514283}.

\bibitem{LimNeufeldSabanisZhang2023}
D.-Y.~Lim, A.~Neufeld, S.~Sabanis and Y.~Zhang,
\emph{Non-asymptotic estimates for TUSLA algorithm for non-convex learning with applications to neural networks with ReLU activation function},
IMA Journal of Numerical Analysis \textbf{44}(3), 1464--1559, 2024.
\url{https://doi.org/10.1093/imanum/drad038}.

\bibitem{ChengBartlett2018}
X.~Cheng and P.~L.~Bartlett,
\emph{Convergence of Langevin MCMC in KL-divergence},
Algorithmic Learning Theory, Proceedings of Machine Learning Research \textbf{83}, 2018.
\url{https://arxiv.org/abs/1705.09048}.

\end{thebibliography}
\end{document}